\documentclass[10pt,twocolumn,letterpaper]{article}
\usepackage[pagenumbers]{cvpr}
\usepackage{graphicx}
\usepackage{amsmath,amssymb}
\usepackage{booktabs}
\usepackage{multirow}
\usepackage{pifont}
\usepackage{xcolor}
\definecolor{cvprblue}{rgb}{0.21,0.49,0.74}
\usepackage[pagebackref,breaklinks,colorlinks,allcolors=cvprblue]{hyperref}
\usepackage[capitalize]{cleveref}

\newcommand{\bq}{BlurQuery}
\newcommand{\px}{\,px}

\newcommand{\best}[1]{\textbf{#1}}

\title{BlurQuery: Blur in Physical Pixels as an Acquisition Test for Vision Models}
\author{Cooper Maira\thanks{Corresponding author: \href{mailto:cmaira@tulane.edu}{cmaira@tulane.edu}.}\qquad Brian Summa\thanks{Funding author.}\\
Department of Computer Science\\
Tulane University}
\hypersetup{
  pdftitle={BlurQuery: Blur in Physical Pixels as an Acquisition Test for Vision Models},
  pdfauthor={Cooper Maira and Brian Summa}
}

\begin{document}
\maketitle

\begin{abstract}
Two questions can determine whether an acquired image is suitable for a vision model: how much blur can the model tolerate, and was every region captured within that tolerance? Existing tools answer neither. Blur detectors produce binary masks, focus measures yield content-dependent unitless scores, and dedicated defocus estimators remain inaccurate. We present BlurQuery, a zero-shot, reference-free method that predicts a dense blur map in physical pixels from a single image. BlurQuery outperforms a dedicated defocus estimator on RTF (MAE 0.050 vs.\ 0.077), while a single blur threshold transfers across 441 SlideInspect whole-slide images and stains, achieving per-slide Dice 0.644 versus 0.425 for the best released pathology tool. On multi-plane fluorescence z-stacks, BlurQuery also predicts when a pathology foundation model's features begin to drift (AUC 0.85 vs.\ $\leq$ 0.602 for other focus measures, over 16 slides). Because BlurQuery reports blur in a consistent physical unit, a model's tolerance to blur can be measured once and applied to any acquisition. This converts a blur map into a credibility map that shows where predictions such as P(cancer) can be trusted, where they become unreliable, and which regions should be re-acquired. The result extends beyond microscopy. On real optical defocus in natural photographs, BlurQuery predicts feature drift across five vision models better than classical focus measures. We also release a new training dataset containing more than 10,000 motion-blur clips captured at 2.7K and 240 fps, with ABME interpolation used to synthesize realistic exposure-integrated blur and SEA-RAFT optical flow providing dense pixel-level supervision.
\end{abstract}

\noindent\textbf{Code:} \href{https://github.com/coopermaira/BlurQuery}{github.com/coopermaira/BlurQuery}\\
\textbf{Model weights:} \href{https://doi.org/10.5281/zenodo.24694775}{doi.org/10.5281/zenodo.24694775}

\section{Introduction}
\label{sec:intro}

Images are increasingly acquired for models rather than for people. A slide scanner feeds a pathology foundation model; a camera feeds a detector or an embedding index. The operator of such a system must decide, at acquisition time and without a reference image, whether what was captured is good enough for the model that will consume it. For blur, the most common acquisition defect, that decision has two parts: \emph{how much blur does this model tolerate}, and \emph{was every region captured within that tolerance}, or must some of it be acquired again?

Neither part can be answered with the tools in use today. Blur detectors~\cite{shi2014cuhk,zhao2018dut,jin2023ddffnet} and pathology quality-control tools~\cite{janowczyk2019histoqc,weng2024grandqc,haghighat2022pathprofiler,scotto2026slideinspect} output masks: blurred or not, according to whoever annotated the training set. Focus measures, classical~\cite{krotkov1988focusing,nayar1994sff,pertuz2013focus} or learned~\cite{wang2020focuslitenn}, output scores that rank the focal planes of one field well, but whose value depends on the content, the stain and the sensor, so the same score can mean different amounts of blur when these vary. Defocus estimators~\cite{zhuo2011defocus,lee2019dmenet} do target a physical amount that is scene agnostic, but are trained for one blur type on one domain and, as we show, are less accurate than the method proposed here even on their own benchmark. A model's blur tolerance cannot be written down in any of these outputs, and so it cannot be checked against a new acquisition.

We present \bq{}, which predicts from a single image a dense map of blur in \emph{physical pixels}: the width of the local point-spread function, in a unit defined so that a motion streak of length $L$ reads $L$ and independent blurs add in quadrature (\cref{sec:method}). \bq{} is reference-free and, in the following sense, zero-shot: it is trained on synthetic motion blur and calibrated with a short self-supervised stage on unlabelled images, and it is never trained on the images or labels of any benchmark in this paper. A locality-restricted inference mode gives seamless maps of images of any size.

\begin{figure*}[t]
\centering
\includegraphics[width=\linewidth]{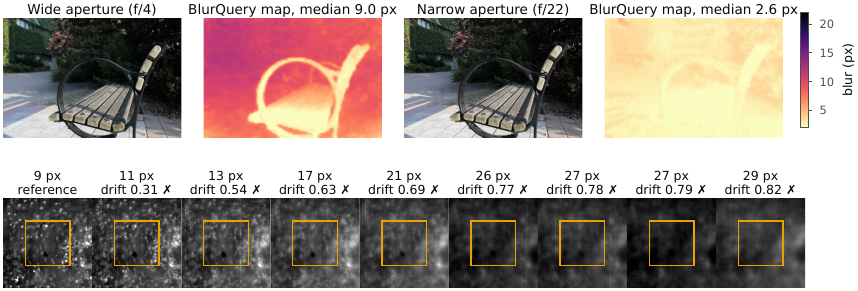}
\caption{\textbf{Blur in physical pixels, from one image.} \emph{Top:} a DPDD scene~\cite{abuolaim2020dpdd} at wide and narrow aperture with \bq{}'s maps on one colour scale; no reference image is used. \emph{Bottom:} one tissue tile on the nine focal planes of a fluorescence z-stack, ordered by its \bq{} reading (box: the tile; surround shown for context). Drift is $1-\cos$ between the UNI2-h~\cite{chen2024uni} feature on that plane and on the sharpest plane; \ding{55} marks drift above the model's noise floor.}
\label{fig:teaser}
\end{figure*}

The unit is what the rest of the paper builds on (\cref{fig:teaser}). Our claims, in the order the experiments establish them:

\begin{itemize}
\item \textbf{A blur estimator whose output is a physical unit.} \bq{} predicts a dense blur map in pixels, zero-shot and without a reference image; the amount is correct on real defocus, and one threshold in that unit transfers across slides and stains (\cref{sec:amount,sec:slideinspect}).
\item \textbf{A model's blur tolerance becomes measurable.} From a single image, \bq{} predicts when a foundation model's features drift from their in-focus value, giving a tolerance curve and an operating point that carry over to held-out slides, and the same holds for vision models on photographs (\cref{sec:tolerance,sec:dpdd}).
\item \textbf{A blur map becomes a credibility map.} Read through the tolerance curve, the map gives the expected change in a classifier's output per region and shows which regions must be re-acquired (\cref{sec:cred}).
\item \textbf{A dataset.} We release the motion-blur training corpus: 2.7K, 240\,fps footage with exposure-integrated blur and dense per-pixel blur-amount labels (\cref{sec:data}).
\end{itemize}

We also audit the labels and splits of two standard focus benchmarks (\cref{sec:focus}), and report where \bq{} loses: to supervised blur detectors on their own benchmarks and to classical measures when only defocused small tiles are ranked.

\section{Related work}
\label{sec:related}

\paragraph{Focus measures.} Gradient- and Laplacian-based operators such as Tenengrad~\cite{krotkov1988focusing} and the sum-modified Laplacian (SML)~\cite{nayar1994sff} were designed to pick the sharpest of several views of the same content~\cite{pertuz2013focus}, where their dependence on content cancels. Learned focus-quality scores for pathology~\cite{wang2020focuslitenn,hosseini2020focuspath,senaras2018deepfocus} regress or classify focus level on tiles. All produce one unitless score per tile.

\paragraph{Blur detection and defocus estimation.} Blur detection segments the blurred region of a photograph~\cite{shi2014cuhk,zhao2018dut,yi2016lbp,jin2023ddffnet}; its target is a human-drawn boundary whose position differs between datasets (\cref{sec:amount}). Defocus map estimation predicts a per-pixel blur radius~\cite{zhuo2011defocus,lee2019dmenet,dandres2016rtf} and is the closest prior task to ours; existing estimators are trained for defocus in photographs only. We compare with the released outputs of DMENet~\cite{lee2019dmenet} and D-DFFNet~\cite{jin2023ddffnet}.

\paragraph{Quality control in digital pathology.} HistoQC~\cite{janowczyk2019histoqc}, PathProfiler~\cite{haghighat2022pathprofiler}, GrandQC~\cite{weng2024grandqc} and SlideInspect~\cite{scotto2026slideinspect} flag artifacts, including out-of-focus regions, with rules or supervised segmenters. Kohlberger~\etal~\cite{kohlberger2019focus} showed that focus quality changes the output of a cancer detector. These tools decide ``blurred'' by annotation; none states how much blur a given downstream model can absorb.

\paragraph{Blur and model robustness.} That recognition models degrade under blur is well established~\cite{dodge2016quality,hendrycks2019robustness}, using synthetic blur of known strength. We address the inverse problem: on a real capture with unknown blur, predict from the image alone whether the model's features have moved, which we evaluate in the style of selective prediction~\cite{geifman2017selective}.

\section{BlurQuery}
\label{sec:method}

\subsection{A physical unit for blur}
Let $k$ be the local point-spread function (PSF) in image pixels, with centroid $\mu$. We define the blur amount
\begin{equation}
s \;=\; \sqrt{12}\,\Big(\textstyle\int \lVert x-\mu\rVert^2\, k(x)\,dx\Big)^{1/2},
\label{eq:unit}
\end{equation}
i.e.\ $\sqrt{12}$ times the RMS radius of the PSF. It is a second moment in image pixels, not a description of the PSF's shape and not an axial focus error. The constant makes a uniform motion streak of length $L$ read $s=L$; an isotropic Gaussian of per-axis standard deviation $\sigma$ reads $s=\sqrt{24}\,\sigma$. Second moments add under convolution, so for independent blurs
\begin{equation}
s(k_1 * k_2)^2 \;=\; s(k_1)^2 + s(k_2)^2 .
\label{eq:quad}
\end{equation}
The rule is exact where the kernel is constant over its support; at depth and motion boundaries blur is not a convolution and it holds only approximately. This gives one scalar that is defined for motion, defocus and their combination, converts exactly to the units of existing defocus benchmarks, and obeys a composition rule that can be imposed in training without labels.

\subsection{Model and training}
\bq{} is a DINOv3 ViT-L/16 encoder~\cite{simeoni2025dinov3} with a DPT head~\cite{ranftl2021dpt} (256 channels, taps at layers 5, 11, 17 and 23, Softplus output), about 300M parameters, predicting $s$ per pixel. Training has two stages.

\paragraph{Stage 1: supervised motion blur.} We regress $s$ on synthetic non-uniform motion blur rendered from high-frame-rate video (\cref{sec:data}): frames are interpolated, averaged in linear light over a simulated exposure, and labelled per pixel with the length of the optical-flow path over that exposure, which equals $s$ for a straight, evenly exposed streak and is within 10\% of it at 87\% of training pixels (supplement, Sec.~S6). The encoder is unfrozen (learning rate $10^{-5}$; head $10^{-4}$; AdamW; Huber loss; 25 epochs). The resulting model orders blur well within an image but its absolute level depends on content and input size, and it has never seen defocus.

\paragraph{Stage 2: self-supervised calibration.} For 500 steps we fine-tune on unlabelled microscopy images (slide scans and focus ladders; none from any benchmark below) with losses that need no blur labels. Each training group holds one crop and two copies re-blurred with known, spatially varying kernels $K$ of amount $a$ (disc, ring, Gaussian, motion and mixtures, up to 60\px{}), rendered through a simulated sensor. The losses are: (i) \emph{re-blur consistency}, $s(I*K)^2 - s(I)^2 = a^2$, which enforces \cref{eq:quad} and is the main signal; (ii) an \emph{anchor}, a fixed floor of 1.6\px{} for crops downsampled 6--8$\times$, which pins the absolute level; (iii) \emph{photometric invariance} to brightness, contrast and colour changes; and (iv) \emph{size consistency}, equal readings for the same pixels in crops of different size. The order of the stages matters more than the form of the losses: training both stages jointly from the pretrained encoder, or calibrating without Stage~1, reaches F1 0.76--0.77 on a SlideInspect development subset against 0.82 for the two-stage recipe, and richer loss formulations added nothing (supplement, Tab.~S9). This stage is what makes readings comparable between images (\cref{sec:amount}).

\subsection{Local inference}
With global attention every reading depends on the whole field, so tiled inference is inconsistent across tile borders. At inference we restrict attention to a neighbourhood of radius 32 tokens, pin the rotary position embedding to a fixed grid, and replace the image-dependent global states (class and register tokens, head normalisation statistics) with constants computed once from 32 unlabelled reference images of the domain (COCO val2017~\cite{lin2014coco} for photographs; for microscopy, 32 unlabelled tiles from SlideInspect slides, the only benchmark data the method touches). Each reading then depends only on its surroundings. Images too large for one pass are processed in windows with 2{,}048\px{} of context; windowed and single-pass maps differ by 0.016\px{} on average, so maps of any size have no seams. Unless noted, \bq{} results use this mode and one set of weights.

\subsection{Training data release}
\label{sec:data}
Stage~1 needs dense blur-amount labels, which public deblurring sets~\cite{nah2017gopro,rim2022rsblur} do not provide. We recorded 6{,}778 action-camera videos at 2.7K ($2704\times1520$) and 240\,fps and cut them into 13{,}870 clips. Blur is synthesised by averaging frames over a simulated exposure in linear light with trapezoidal weights; to keep long streaks continuous, ABME~\cite{park2021abme} inserts 1, 3 or 7 intermediate frames, chosen per clip so that motion between consecutive frames stays under about 2\px{}. SEA-RAFT~\cite{wang2024searaft} optical flow between consecutive frames, accumulated along the exposure, gives the per-pixel blur amount and an uncertainty estimate. The release contains 194{,}999 images with dense labels.

\section{Is the amount right?}
\label{sec:amount}

\paragraph{Defocus amount (RTF).} RTF~\cite{dandres2016rtf} provides 22 real photographs with per-pixel defocus ground truth as a Gaussian $\sigma$. We convert \bq{}'s map with $\sigma = s/\sqrt{24}$ and fit nothing. DMENet~\cite{lee2019dmenet}, a network trained specifically for defocus map estimation, is scored from its released outputs with the same scorer. \bq{} has the lower error at all three noise levels of the protocol, and the paired difference excludes zero each time (\cref{tab:rtf}). For context, the DMENet paper reports an MAE on RTF of 0.088 for DMENet (0.077 from its released outputs under our scorer), 0.106 for the regression method of~\cite{dandres2016rtf} and 0.143 for Zhuo and Sim~\cite{zhuo2011defocus}; \bq{}'s 0.050--0.078 is below all of these, with the caveat that those figures come from that paper's scorer and not ours. Its readings are compressed (0.79--0.88 of the truth) but well ordered (Spearman 0.92--0.94 vs.\ 0.88--0.92). The Stage-1 model alone reads about 35\% low and degrades quickly with noise (MAE 0.106 / 0.137 / 0.200), so the calibration stage, which saw no photographs, is what transfers the unit to defocus.

\begin{table}[t]
\centering\small
\setlength{\tabcolsep}{4pt}
\begin{tabular}{@{}lcccc@{}}
\toprule
 & \multicolumn{2}{c}{MAE $\downarrow$} & & \\
\cmidrule(lr){2-3}
Noise $\sigma_n$ & DMENet~\cite{lee2019dmenet} & \bq{} & $\Delta$MAE, 95\% CI & Ratio \\
\midrule
0   & 0.077 & \best{0.050} & $[-0.040,-0.012]$ & 0.88 \\
1   & 0.101 & \best{0.065} & $[-0.057,-0.015]$ & 0.84 \\
1.6 & 0.158 & \best{0.078} & $[-0.105,-0.056]$ & 0.79 \\
\bottomrule
\end{tabular}
\caption{\textbf{Defocus amount on RTF} (22 real images, error in Gaussian $\sigma$). \bq{} is zero-shot with a fixed unit conversion. $\Delta$MAE is the paired image bootstrap of ours minus DMENet; ratio is the median of predicted over true blur.}
\label{tab:rtf}
\end{table}

\paragraph{Blur-region detection.} \bq{} was never trained to segment blur, yet cutting its map at one level per dataset gives a competitive detector (supplement, Tab.~S8). On CUHK~\cite{shi2014cuhk}, DUT~\cite{zhao2018dut} and EBD~\cite{jin2023ddffnet} it is ahead of the classical LBP~\cite{yi2016lbp} (F$_\beta$ 0.941 / 0.928 / 0.807 vs.\ 0.917 / 0.873 / 0.705) and 0.03 and 0.01 behind D-DFFNet~\cite{jin2023ddffnet}, which is supervised on such masks, on CUHK and DUT (0.974 / 0.939; small gaps, statistically resolved). On the 300 nearly all-in-focus images of EBD the order reverses (MAE 0.036 vs.\ 0.285): a detector trained on images that always contain blur has no notion of ``none''. The level differs between sets (3.7, 4.8, 6.4\px{}), as expected: each was annotated by different people with their own view of how much blur counts as blurred, and rescaling by image size does not reconcile them (supplement).

\section{One threshold across slides and stains}
\label{sec:slideinspect}

\paragraph{Setup.} The SlideInspect test set~\cite{scotto2026slideinspect} has 441 whole-slide images at 5$\times$ (2\,\textmu m/px) in four stains (289 H\&E, 96 IHC, 28 PAS, 28 trichrome) with manual masks of out-of-focus tissue; 56 slides contain blur. Slides are resampled to 0.5\,\textmu m/px, the scale fixed before any result was seen, and processed whole. Every tissue pixel is scored (7.9 billion; positive if marked out of focus). The threshold is chosen on one half of the slides and applied to the other, with halves stratified by organ. We ran every released tool we could obtain on the same slides: GrandQC~\cite{weng2024grandqc} at its native 5$\times$, FocusLiteNN~\cite{wang2020focuslitenn}, HistoQC's blur module~\cite{janowczyk2019histoqc}, PathProfiler~\cite{haghighat2022pathprofiler} and five classical measures, each in its best configuration and with its threshold chosen by the same two-fold procedure.

\begin{table}[t]
\centering\small
\setlength{\tabcolsep}{2.6pt}
\begin{tabular}{@{}lcccccc@{}}
\toprule
 & \multicolumn{2}{c}{Ranking (AUC)} & \multicolumn{3}{c}{One threshold} & \\
\cmidrule(lr){2-3}\cmidrule(lr){4-6}
Method & pooled & in-slide & F1 & Dice & FF\,\% & Slide \\
\midrule
PathProfiler~\cite{haghighat2022pathprofiler} & 0.607 & 0.795 & 0.072 & 0.105 & 1.31 & 0.607 \\
HistoQC~\cite{janowczyk2019histoqc} & 0.922 & 0.892 & 0.267 & 0.257 & 0.38 & 0.826 \\
GrandQC~\cite{weng2024grandqc} & 0.844 & 0.775 & 0.390 & 0.425 & 1.71 & 0.868 \\
FocusLiteNN~\cite{wang2020focuslitenn} & 0.966 & 0.909 & 0.384 & 0.377 & 0.31 & 0.908 \\
DMENet~\cite{lee2019dmenet} & 0.925 & 0.818 & 0.220 & 0.355 & 4.46 & 0.764 \\
Energy of Laplacian & 0.970 & 0.924 & 0.429 & 0.373 & 0.20 & 0.900 \\
\bq{} (zero-shot) & \best{0.993} & \best{0.954} & \best{0.783} & \best{0.644} & \best{0.12} & \best{0.986} \\
\midrule
SlideInspect~\cite{scotto2026slideinspect}$^\dagger$ & -- & -- & -- & 0.677 & -- & -- \\
\bottomrule
\end{tabular}
\caption{\textbf{Out-of-focus tissue on 441 SlideInspect slides.} Dice is the per-slide mean over the 56 slides with blur; F1 pools all pixels; FF is tissue falsely flagged on the 385 clean slides; Slide is slide-level AUC. $^\dagger$Supervised model trained on this distribution, weights not released; number from its supporting information (averaging not specified, see text).}
\label{tab:si}
\end{table}

\begin{figure}[t]
\centering
\includegraphics[width=0.92\linewidth]{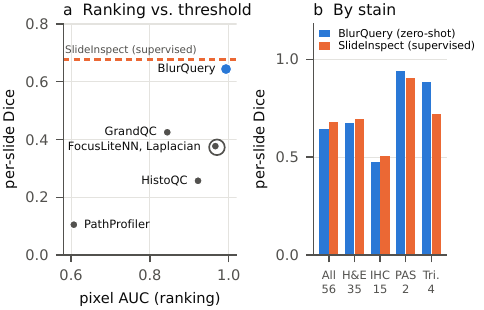}
\caption{\textbf{SlideInspect.} (a) Tools that rank pixels almost as well as \bq{} still reach only about half its Dice when one threshold must serve all slides. (b) Per-slide Dice by stain against SlideInspect's own supervised model (published numbers); labels give the number of blurred slides.}
\label{fig:si}
\end{figure}

\paragraph{Results.} A focus score that depends on content cannot carry a fixed threshold: the value that means blurred on one stain or tissue means sharp but low-contrast on another. This experiment shows it. The energy of Laplacian ranks pixels nearly as well as \bq{} (AUC 0.970 vs.\ 0.993), yet with one threshold its F1 is 0.429 against 0.783 (\cref{fig:si}a). Its scores shift with stain and tissue, so no single cut-off is right for all slides; \bq{}'s do not, and the two halves of the data independently select thresholds of 11.34 and 11.48\px{}. The margin comes from calibration, not from sharper ranking. \bq{} is ahead of every released tool on every metric (\cref{tab:si}), though its false-flag lead over the Laplacian is not significant ($[-0.23,+0.08]$ points); against GrandQC, the pre-registered primary comparison, the slide-bootstrap differences are Dice $+0.220$ $[+0.122,+0.320]$ and F1 $+0.393$ $[+0.297,+0.500]$. Nor does a defocus estimator supply such a threshold: scored the same way, the released DMENet~\cite{lee2019dmenet} reaches F1 0.220 (supplement, Sec.~S10).

\paragraph{Against SlideInspect's own model.} The dataset's authors report a supervised segmenter trained on the same distribution; its weights are not released, so we compare with the published numbers. The publication does not state whether its Dice is averaged per slide or pooled over all pixels, nor over which tissue mask, and the conclusion depends on which. If it is a per-slide average, \bq{} does not match it: Dice 0.644 vs.\ 0.677 overall, 0.672 vs.\ 0.697 on H\&E and 0.473 vs.\ 0.507 on IHC; it is ahead on the two small stain groups (PAS, 2 slides; trichrome, 4 slides; \cref{fig:si}b), at lower sensitivity and higher precision (0.630 / 0.765 vs.\ 0.751 / 0.617). If it is pooled, \bq{} is ahead: its pooled Dice is 0.783 (the F1 of \cref{tab:si}) against 0.677. Since we cannot tell, we claim only the weaker reading: a method never trained on this data comes within 0.03 Dice of the supervised model.

\subsection{Whole-tile focus benchmarks and their labels}
\label{sec:focus}
The two standard focus-quality benchmarks in pathology score one number per tile; we reduce \bq{}'s map to its median (FocusPath~\cite{hosseini2020focuspath}) or 90th percentile (TCGA@Focus~\cite{wang2020focuslitenn}) over tissue. On FocusPath (Spearman correlation with focal distance, 8{,}640 tiles of nine slides) the released FocusLiteNN and DenseNet-13 score above \bq{} (0.895 and 0.934 vs.\ 0.876), but the published split divides tiles at random, so every test slide was seen in training. Retrained with whole slides held out, DenseNet-13 falls to 0.731 and ResNet-50 to 0.829; among methods that have not seen the test slides, \bq{} is the most accurate. On TCGA@Focus (14{,}371 tiles) \bq{} trails the learned scores under the released labels, but a blind audit found many of those labels wrong (167 of 581 tiles labelled out of focus because of pen marks are sharp); with them corrected, no difference between methods is significant (supplement, Secs.~S1 and S2).

\section{Measuring a model's blur tolerance}
\label{sec:tolerance}

\begin{table}[t]
\centering\small
\setlength{\tabcolsep}{3.4pt}
\begin{tabular}{@{}lcccccc@{}}
\toprule
Slide & \bq{} & FL & FL\,2$\times$ & SML & HQC & Ten. \\
\midrule
1 & \best{0.899} & 0.738 & 0.736 & 0.608 & 0.579 & 0.452 \\
2 & \best{0.915} & 0.760 & 0.708 & 0.702 & 0.710 & 0.532 \\
3 & \best{0.949} & 0.728 & 0.709 & 0.620 & 0.664 & 0.467 \\
4 & \best{0.905} & 0.685 & 0.644 & 0.508 & 0.523 & 0.447 \\
5 & \best{0.820} & 0.537 & 0.528 & 0.500 & 0.403 & 0.349 \\
6 & \best{0.824} & 0.616 & 0.610 & 0.634 & 0.540 & 0.460 \\
\midrule
Mean, 6 & \best{0.885} & 0.677 & 0.656 & 0.595 & 0.570 & 0.451 \\
Mean, 16 & \best{0.847} & 0.602 & 0.592 & 0.548 & 0.518 & 0.436 \\
\bottomrule
\end{tabular}
\caption{\textbf{Can a focus score tell, from one image, that a model's features have changed?} AUC of each focus score, read on one tile z-level's image alone, for predicting whether that z-level's UNI2-h features have drifted (\cref{sec:tolerance}), on the six slides used to fit thresholds; Mean, 16 adds the ten other slides (supplement, Sec.~S7). FL: FocusLiteNN; HQC: HistoQC blur score; Ten.: Tenengrad. Over the six slides \bq{}'s mean has 95\% CI $[0.849, 0.923]$ and its lead over the best other score is $+0.208$ $[+0.175,+0.239]$; over all sixteen, $[0.789, 0.885]$ and $+0.245$ $[+0.203,+0.291]$.}
\label{tab:tol}
\end{table}

\begin{figure*}[t]
\centering
\includegraphics[width=\linewidth]{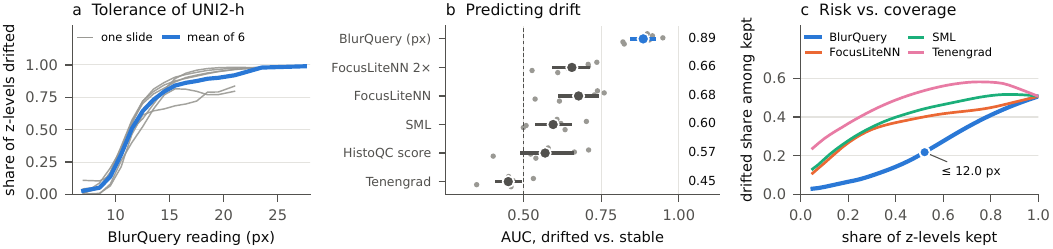}
\caption{\textbf{Blur tolerance of a pathology foundation model on fluorescence z-stacks} (six slides, 3.6M tile z-levels from tiles whose reference reads under 10\px{}). (a) Share of tile z-levels drifted, against their \bq{} reading. (b) AUC of each focus score for predicting drift; large markers: mean over slides with 95\% CI. (c) Drifted share among the tile z-levels each score would keep, mean over slides; the dot is the operating point at which 20\% of kept tile z-levels are drifted, reached by keeping readings up to 12.0\px{}.}
\label{fig:tol}
\end{figure*}

A unit that transfers lets us ask a new question: how do model's embeddings drift as blur increases and how much blur can a specific task tolerate?

\paragraph{Data.} We use a multi-plane fluorescence slide scanner based on structured illumination, which records each strip of a slide in two emission channels on nine focal planes, one pass of the sensor per z distance, so that planes can later be fused. Sixteen prostate slides were scanned, and the nine planes of each strip are registered by maximising Pearson correlation. Each plane is converted to a brightfield-like rendering by the scanner's standard pipeline and embedded with UNI2-h~\cite{chen2024uni}, a public pathology foundation model (tiles of 183 native pixels, resized to 224; class token). The tissue surface is uneven, so different tiles are in focus on different planes and everything is done per tile. We call one tile captured at one z distance a \emph{tile z-level}; it is the unit of every statistic below.

\paragraph{Drift label.} A tile's \emph{reference} is its z-level with the lowest \bq{} reading (mean of the two channels), and the drift of each of its other z-levels is $1-\cos$ between its UNI2-h feature and the reference feature. Some drift occurs without meaningful blur, and the data contain no repeat capture at equal focus to measure it directly. As a proxy we use the z-levels whose reading is within 1\px{} of their tile's reference (84\% of tiles have one; supplement, Sec.~S7): about as sharp as the reference, they differ from it through sensor noise, residual misregistration and depth. The 95th percentile of their drift is the slide's \emph{noise floor}, and a z-level is \emph{drifted} if its drift exceeds it, \emph{stable} otherwise. The label needs the whole stack; in routine use a tile is captured once and only a focus score read from that image is available. The question is whether that score predicts the label.

\paragraph{Protocol.} Drift from a blurred reference does not measure tolerance, so all statistics, including the noise floor, use tiles whose reference reads under 10\px{} (762{,}861 tiles and 6.1M tile z-levels on sixteen slides; all tiles in supplement, Sec.~S7). Thresholds and tolerance curves need stacks that span the blur range, so they are fitted on the six slides on which at least 60\% of tiles have such a reference (a rule fixed after the first four slides and before the remaining twelve were processed; 3.6M tile z-levels, 34--65\% drifted). The other ten, where most tiles never reached focus and on six of which the tiles that did have nearly flat stacks (supplement, Sec.~S7), are held out. We compare \bq{} with FocusLiteNN~\cite{wang2020focuslitenn} at native and 2$\times$ scale, SML~\cite{nayar1994sff}, Tenengrad~\cite{krotkov1988focusing} and HistoQC's blur score~\cite{janowczyk2019histoqc}, per slide, in two ways:

\emph{(1) Ranking:} the AUC with which the score separates drifted from stable tile z-levels (0.5 is chance).

\emph{(2) Filtering:} the share of drifted z-levels among the half the score reads as sharpest, as a quality-control step would keep them. A poorly discerning method leaves that share at the slide's base rate; a better method lowers it.

\paragraph{The tolerance curve.} The drifted share stays low up to about 9\px{} and then rises steeply, passing 50\% between 11 and 12\px{} and reaching 0.80--0.98 at 20--22\px{} (\cref{fig:tol}a). The shape repeats across slides.

\paragraph{Predicting drift.} Over all sixteen slides \bq{} separates drifted from stable tile z-levels with mean AUC 0.847 $[0.789, 0.885]$, against 0.602 for the best alternative, and leads on every slide with an interval excluding zero ($+0.074$ to $+0.451$). On the six slides used for calibrating the threshold, the figures are 0.885 against 0.677 ($+0.155$ to $+0.283$; \cref{tab:tol}, \cref{fig:tol}b). Classical measures are near or below chance: on fluorescence, gradient energy follows how much bright structure a tile contains more than how well it is focused, so across tiles it carries little information about focus. DMENet~\cite{lee2019dmenet}, the most similar model to ours, run on two strips of each slide, reaches 0.664 where \bq{} reaches 0.873 on the same strips, level with FocusLiteNN (0.680; supplement, Sec.~S7). In the filtering test on the six slides, 51\% of tile z-levels are drifted before any filtering. The half kept by \bq{} is reduced to 20\% drifted; the half kept by FocusLiteNN, 40\%; by SML, 44\%; and by Tenengrad, 53\%, no better than a random half (\cref{fig:tol}c).

\begin{figure*}[t]
\centering
\includegraphics[width=\linewidth]{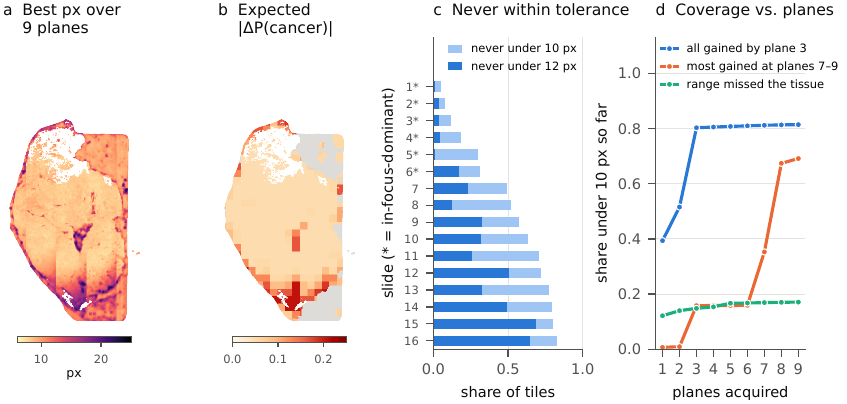}
\caption{\textbf{What a nine-plane acquisition actually captured.} (a) Best \bq{} reading over the nine planes for every tile of one slide (strips shown side by side). (b) The same slide as a credibility map: expected change in P(cancer) per 2\,mm region, from the curve of the other five slides (grey: tiles outside the classifier's regions). (c) Share of tiles on each of 16 slides that no plane captured under 10\px{} or 12\px{}. (d) Coverage as planes are added in acquisition order, for three slides with different failure modes.}
\label{fig:cred}
\end{figure*}

\paragraph{An operating point that transfers.} A quality-control rule keeps a tile z-level if its \bq{} reading is at or below a threshold. Raising the threshold keeps more z-levels but lets more drifted ones through. We fix a \emph{budget}, the share of kept z-levels that may be drifted, and take the highest threshold that meets it. On the six slides together, a 20\% budget requires a threshold of 12.0\px{} $[11.6, 12.4]$, at which 52\% of tile z-levels are kept; a 10\% budget gives 10.2\px{} $[9.7, 10.6]$. To test whether such a threshold carries over to a slide it was not set on, we first hold out each of the six slides in turn, set the threshold on the other five (11.8--12.1\px{}) and apply it to the held-out slide. With the 20\% budget, the share of kept z-levels that are in fact drifted on the held-out slide is 15--26\%; with the 10\% budget, 5--15\%. We then apply the six-slide thresholds unchanged to the ten other slides. On six of them under 20\% of z-levels drift even without filtering, so the test is informative on the four with high drift (39--83\%): there the 12.0\px{} threshold leaves 10\%, 10\%, 11\% and 14\% drifted (supplement, Sec.~S7). A threshold in pixels, set on some scans, therefore holds its budget on others to within six points in all six leave-one-out cases and on four of four informative held-out slides (\cref{fig:tol}b).

\paragraph{Effect on predictions.} Feature drift reaches the classifier. We use an in-house prostate cancer classifier, under development for this scanner: an attention-based multiple-instance head~\cite{ilse2018abmil} on UNI2-h features that gives a P(cancer) for each 2\,mm tissue region. It was trained on fused images of 41 slides from nine patients, leave-one-patient-out, so every slide here is scored only by classifier heads that never saw its patient. We compare the P(cancer) a region receives from a single z-level with its \emph{in-focus prediction}, made from each tile's sharpest z-level as chosen by SML, so the reference does not depend on \bq{}. The difference grows with the z-level's \bq{} reading: 0.04 on average below 8\px{}, 0.12 at 12--14\px{} and 0.21 above 20\px{}. A call is \emph{flipped} when the two predictions fall on opposite sides of 0.5; flipped calls rise from 5\% to 23\%, and the mean P(cancer) of benign regions from 0.16 to 0.34 (supplement, Sec.~S7). The filtering test applied to these predictions gives the same order: the half of region z-levels that \bq{} reads as sharpest changes less than the half SML picks, on all six slides (differences $-0.012$ to $-0.056$, all intervals below zero). On the ten other slides the change also grows with the reading on every slide, but is smaller (0.02 at 8--10\px{}, 0.10 above 20\px{}), as expected when the in-focus prediction is itself computed from blurred tiles (supplement, Sec.~S7). There the error takes the other direction: P(cancer) of cancer regions falls from 0.45 to 0.28. Blur therefore costs the classifier both ways, raising false alarms on benign tissue and missing cancer; over all sixteen slides benign regions rise from 0.15 to 0.23 while cancer regions fall from 0.49 to 0.35, and the AUC within a blur bin falls from 0.92 to 0.71.

\paragraph{Other microscopes.} We repeated the drift protocol, without the classifier heads, on focus stacks from two other fluorescence microscopes (B and C; skin and prostate; 9 scans, about 21{,}000 tiles, 3--5 planes each), resampled to 0.5\,\textmu m/px, with the drift threshold fixed at the mean noise floor of the six slides above (supplement, Sec.~S8). On B, \bq{} leads the best other score on all four slides (pooled AUC 0.873 vs.\ 0.805; all intervals above zero). On C, whose planes are separate scans and whose noise floor is twice as high, it leads on three of four cases and trails on the fourth, and against C's own floor the pooled lead is not distinguishable from zero. The 10\% and 20\% budgets fall at 13.1 and 16.1\px{} on B and 13.6 and 17.5\px{} on C (own floor), against 14.3 and 16.8\px{} for the thresholds above at this sampling.

\section{From blur map to credibility map}
\label{sec:cred}

\begin{figure*}[t]
\centering
\includegraphics[width=\linewidth]{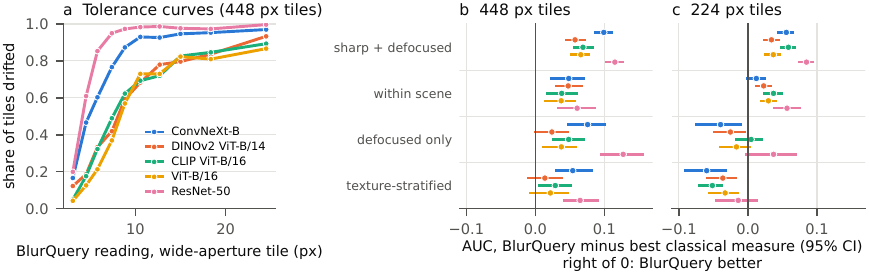}
\caption{\textbf{Real optical defocus, five vision models} (DPDD, 500 scenes). (a) Share of wide-aperture tiles whose features drift, by decile of \bq{} reading. (b, c) AUC for predicting drift, \bq{} minus the best of three classical measures chosen post hoc, in four designs, with scene-bootstrap 95\% CIs; colours as in (a).}
\label{fig:dpdd}
\end{figure*}

\paragraph{Construction.} Once a tolerance curve has been measured on calibration slides, it can annotate a new acquisition from \bq{}'s readings alone, without an in-focus reference and without running the classifier. We build the curve in the unit of the classifier's output: $g(s)$ is the mean absolute change in P(cancer) from the in-focus prediction for a 2\,mm region whose tiles have median reading $s$ (0.05 below 8\px{}, 0.11 at 12\px{}, 0.22 at 20\px{}). For a new scan we read each region with \bq{} and look up $g$ at that reading; a region reading 12\px{}, for example, is expected to be 0.11 away from what an in-focus capture would give. For a z-stack that will be fused, the relevant reading is the best over planes, $s^\star=\min_z s_z$. The map of $g(s^\star)$ over the slide is a \emph{credibility map} (\cref{fig:cred}a,b): the change in the classifier's output to expect from the blur the best plane still has. It rates agreement with an in-focus capture, not correctness. Regions with $s^\star$ above the operating point were never captured within tolerance and can only be fixed by re-acquisition.

\paragraph{What it reveals about an acquisition.} Across all 16 slides (\cref{fig:cred}c), on the six in-focus-dominant slides 5--31\% of tiles were never captured under 10\px{}, and on the other ten, 49--83\%. Because every plane has a reading in the same unit, each plane can be checked against the same threshold, and the cause of a failure can be read from how coverage (the share of tiles with some plane under 10\px{}) grows as planes are added in acquisition order (\cref{fig:cred}d). On six of the ten held-out slides, all nine planes together cover at most 8 percentage points more tissue than the first plane alone: this pattern suggests that the focal range missed most of the tissue, in which case more planes within the same range would not have helped and the range itself would need to move. On one slide, coverage is 16\% after six planes and 67\% after eight, consistent with a focal surface near the end of the range. A relative focus score can pick the best plane of a stack but cannot report that the best plane is not good enough.

\vspace*{-3pt}\section{Beyond microscopy: real defocus in photographs}
\label{sec:dpdd}

\paragraph{Setup.} DPDD~\cite{abuolaim2020dpdd} contains 500 scenes photographed at wide and at narrow aperture from a tripod: real optical defocus with an all-in-focus counterpart. We cut each pair into tiles (224 or 448\px{}, the latter resized to 224 for the models), align each tile pair by Pearson correlation within $\pm8$\px{}, and embed both with five models: ConvNeXt-B~\cite{liu2022convnext}, DINOv2 ViT-B/14~\cite{oquab2024dinov2}, CLIP ViT-B/16~\cite{radford2021clip}, a supervised ViT-B/16~\cite{dosovitskiy2021vit} and ResNet-50~\cite{he2016resnet}. A wide-aperture tile is drifted if $1-\cos$ to its narrow-aperture counterpart exceeds the 95th percentile of the change that an 8\px{} shift of the sharp tile alone produces in that model. \bq{} uses the same weights as everywhere else, with the fixed global states computed from photographs (COCO, \cref{sec:method}) rather than from microscopy. We compare with Tenengrad, SML and the variance of the Laplacian, always taking the best of the three after the fact, and bootstrap over scenes.

\paragraph{Results.} \bq{} separates wide- from narrow-aperture tiles better than any classical measure (AUC 0.879 vs.\ 0.765 at 448\px{}; 0.850 vs.\ 0.756 at 224\px{}), and every model's drifted share rises with the reading (\cref{fig:dpdd}a). The tolerance differs by model: ResNet-50 and ConvNeXt-B drift at smaller blur than the three ViTs.

For predicting drift we report four designs (\cref{fig:dpdd}b,c). When sharp and defocused tiles are pooled, as in any acquisition where focus varies, \bq{} leads the best classical measure for all five models at both tile sizes ($+0.058$ to $+0.115$ at 448\px{}; $+0.034$ to $+0.085$ at 224\px{}). Ranking within each scene, it leads for all five at 448\px{} ($+0.037$ to $+0.060$) and four of five at 224\px{}. When only defocused tiles are ranked, it leads at 448\px{} for four of five models but, at 224\px{}, trails for two and ties for three; stratifying by texture gives a similar pattern, with \bq{} behind for four of five models at 224\px{} ($-0.033$ to $-0.060$).

Classical measures do well on defocused-only small tiles because they partly measure content: on the \emph{sharp} tiles they predict how much a model's features change under a pure 8\px{} shift, with no blur at all (AUC up to 0.66; above \bq{} by 0.07--0.13 for every model and tile size). This helps them rank tiles when all are blurred, and it is what prevents their scores from meaning the same thing on different content.

\section{Limitations}
\label{sec:limits}

\emph{The tolerance study is narrow:} one scanner, one tissue type and one public encoder, and tolerance curves should be fitted per model and acquisition protocol. \emph{The drift label partly depends on \bq{},} which chooses each tile's reference and the near-sharp z-levels behind the noise floor; choosing the reference by Tenengrad instead changes the mean AUCs by under 0.005 (supplement, Sec.~S7). \emph{\bq{} has no notion of signal:} an image of pure noise reads as sharp, so readings should be gated on signal. \emph{Resolution:} the map is on a 16-pixel grid, small blurred regions are localised poorly (supplement, Sec.~S4), and the model is large (300M parameters).

\section{Conclusion}
Reporting blur in a physical unit changes what a blur estimator can be used for. The same number that matches a defocus benchmark transfers as one threshold across hundreds of slides and four stains, locates the blur at which a foundation model's features leave their in-focus value, and shows where an acquisition stayed within that tolerance and where it must be repeated. We release the model, the local-inference code and the training corpus.

{\small
\bibliographystyle{ieeenat_fullname}
\bibliography{refs}
}

\maketitlesupplementary
\setcounter{section}{0}\setcounter{figure}{0}\setcounter{table}{0}\setcounter{equation}{0}\setcounter{footnote}{0}
\renewcommand{\thesection}{S\arabic{section}}
\renewcommand{\thetable}{S\arabic{table}}
\renewcommand{\thefigure}{S\arabic{figure}}
\renewcommand{\theHsection}{S\arabic{section}}
\renewcommand{\theHtable}{S\arabic{table}}
\renewcommand{\theHfigure}{S\arabic{figure}}
\renewcommand{\theHequation}{S\arabic{equation}}

\section{FocusPath}
FocusPath~\cite{hosseini2020focuspath} has 8{,}640 tiles from nine slides, each at 16 focal planes; the metric is the Spearman correlation (SRCC) of a tile score with absolute focal distance $|z|$. \bq{} scores the whole $1024^2$ tile in one pass in local mode and reports the median of its map over tissue (local and tiled inference give the same SRCC). CNN baselines use the mean output over 235\px{} crops at stride 128, as in their test code. Intervals resample slides.

\begin{table}[h]
\centering\small
\setlength{\tabcolsep}{4pt}
\resizebox{\linewidth}{!}{%
\begin{tabular}{@{}lcc@{}}
\toprule
Method & SRCC, 95\% CI & $\Delta$ vs.\ FocusLiteNN \\
\midrule
FocusLiteNN, 10 kernels (released) & 0.895 [0.868, 0.921] & -- \\
FocusLiteNN, 1 kernel (released) & 0.879 [0.847, 0.915] & $-0.016^*$ \\
\bq{} & 0.876 [0.834, 0.912] & $-0.019$ $[-0.048,+0.001]$ \\
Stage 1 only (no calibration) & 0.839 [0.799, 0.882] & $-0.056^*$ \\
Gray variance & 0.831 [0.790, 0.881] & $-0.064^*$ \\
Tenengrad & 0.808 [0.769, 0.866] & $-0.087^*$ \\
DMENet~\cite{lee2019dmenet}, released & 0.580 [0.523, 0.657] & $-0.315^*$ \\
\bottomrule
\end{tabular}
}
\caption{FocusPath, all 8{,}640 tiles. $^*$interval excludes zero. The calibration stage adds 0.037 SRCC although it never saw FocusPath. DMENet is the median of its map at native resolution, its better scale (0.486 at half resolution); \bq{} minus DMENet is $+0.296$ $[+0.223,+0.359]$.}
\end{table}

\paragraph{Slide leakage.} The published protocol splits tiles 60/20/20 at random, so training and test share slides. FocusLiteNN scores 0.896 on its training tiles and 0.893 on its test tiles. The small gap does not rule out slide-level leakage: every slide was in its training set. We retrained DenseNet-13 and ResNet-50 with the published recipe (Adam, negative PLCC on $|z|$, 235\px{} crops, batch 50, 120 epochs) in three folds that each hold out three slides, scoring every tile with the model that did not see its slide (\cref{tab:fpcv}).

\begin{table}[h]
\centering\small
\setlength{\tabcolsep}{3.5pt}
\begin{tabular}{@{}lcccc@{}}
\toprule
Method & All & Fold 0 & Fold 1 & Fold 2 \\
\midrule
\multicolumn{5}{@{}l}{\emph{Trained on tiles of all nine slides}} \\
DenseNet-13, released & 0.934 & 0.946 & 0.921 & 0.933 \\
FocusLiteNN, released & 0.895 & 0.894 & 0.886 & 0.906 \\
\midrule
\multicolumn{5}{@{}l}{\emph{Test slides unseen}} \\
\bq{} (zero-shot) & \best{0.876} & \best{0.894} & 0.834 & \best{0.900} \\
Gray variance & 0.831 & 0.811 & 0.831 & 0.869 \\
ResNet-50, retrained & 0.829 & 0.778 & \best{0.841} & 0.878 \\
DenseNet-13, retrained & 0.731 & 0.567 & 0.809 & 0.838 \\
\bottomrule
\end{tabular}
\caption{FocusPath SRCC by held-out fold. Released models are evaluated on folds whose slides were seen during their original training; retrained models are evaluated on unseen slides.}
\label{tab:fpcv}
\end{table}

\paragraph{Calibration across slides.} Fitting a monotone map from score to $|z|$ on eight slides and testing on the ninth gives a mean error of 1.00 focal levels for \bq{} and 1.15 for gray variance (worst slide 1.59 vs.\ 1.55). Within a slide, SRCC is 0.889 vs.\ 0.859.

\section{TCGA@Focus and two label audits}
TCGA@Focus~\cite{wang2020focuslitenn} has 14{,}371 tiles from 51 organs labelled in or out of focus; all methods are out of domain. \bq{} uses a single whole-tile pass and the 90th percentile of its map over tissue, since out-of-focus tiles are often only partly blurred. As an exception to the default local inference mode, the whole-tile pass here uses global attention. Intervals resample organs.

\paragraph{Marker audit.} 581 tiles are labelled out of focus in a ``marker'' category. One of the authors labelled all of them blind to every method's score: 167 sharp, 213 blurry, 125 partly blurred, 41 unsure, 35 without tissue. Moving the sharp ones to the in-focus class and keeping the blurred ones changes every method's AUC (\cref{tab:tcga}); the marker labels explain much of \bq{}'s deficit under the released labels.

\begin{table}[h]
\centering\small
\setlength{\tabcolsep}{4pt}
\resizebox{\linewidth}{!}{%
\begin{tabular}{@{}lcc@{}}
\toprule
Method & Released labels & After marker audit \\
\midrule
DenseNet-13, released & 0.949 & 0.955 \\
ResNet-50, retrained on FocusPath & 0.943 & 0.943 \\
FocusLiteNN, released & 0.933 & 0.939 \\
\bq{} & 0.896 & 0.938 \\
Gray variance & 0.916 & 0.932 \\
DenseNet-13, retrained on FocusPath & 0.915 & 0.931 \\
\bottomrule
\end{tabular}
}
\caption{TCGA@Focus AUC.}
\label{tab:tcga}
\end{table}

\paragraph{Two-sided audit.} To avoid auditing only our own errors, a second blind audit covered every remaining miss and false alarm of both \bq{} and released DenseNet-13 (the strongest baseline), plus 80 controls that both methods get right: 229 tiles, shown shuffled. Of \bq{}'s 79 audited misses, 52 were sharp; of DenseNet-13's 56, 30 were sharp; of its 38 false alarms, 19 were confirmed sharp and 14 partly blurred. Among controls labelled blurry by the dataset, 4 of 40 were sharp.

\begin{table}[h]
\centering\small
\setlength{\tabcolsep}{3pt}
\resizebox{\linewidth}{!}{%
\begin{tabular}{@{}lcccc@{}}
\toprule
 & & & \multicolumn{2}{c}{Misses / false alarms} \\
\cmidrule(l){4-5}
Labels & \bq{} & DenseNet-13 & \bq{} & DenseNet-13 \\
\midrule
Marker audit only & 0.938 & 0.955 & 151 / 1 & 59 / 52 \\
+ two-sided audit & 0.951 & 0.965 & 100 / 2 & 30 / 40 \\
+ partly blurred dropped & 0.968 & 0.969 & 44 / 2 & 12 / 40 \\
\bottomrule
\end{tabular}
}
\caption{TCGA@Focus after each audit. Differences: $-0.018$ $[-0.043,+0.009]$, $-0.014$ $[-0.039,+0.010]$, $-0.001$ $[-0.026,+0.016]$. Only these two methods' errors were re-audited.}
\end{table}

\paragraph{Ink.} (This paragraph's percentiles were computed with a sibling checkpoint of the same recipe.) Among the audited marker tiles that are sharp, the median tile sits at the 14th percentile of the dataset's in-focus scores for \bq{} (i.e.\ it reads as sharp), at the 80th for FocusLiteNN and at the 61st for gray variance: ink over sharp tissue tends to increase both baseline blur scores. Within slides \bq{} ranks best (mean within-slide AUC 0.962 vs.\ 0.955 for DenseNet-13 and 0.944 for gray variance); the pooled gap is set by partly blurred tiles and cross-slide level.

\section{Synthetic blur regions vs.\ GrandQC}
To test localisation with exact ground truth we blurred regions of 200 in-focus TCGA@Focus tiles (one per slide): Gaussian or disc kernels adding 3--27\px{}, applied in linear light inside thresholded random-field masks covering 15--50\% of the tile at correlation lengths of 24--384\px{}. Thresholds are chosen on half of the organs and tested on the other half (612 images). GrandQC~\cite{weng2024grandqc} is run at its own resolution; the source resolution of the tiles is undocumented, so both plausible values are reported. \bq{} runs in local mode on the whole tile.

\begin{table}[h]
\centering\small
\setlength{\tabcolsep}{3.5pt}
\begin{tabular}{@{}lccc@{}}
\toprule
 & & \multicolumn{2}{c}{GrandQC 10$\times$, source at} \\
\cmidrule(l){3-4}
 & \bq{} & 0.25\,\textmu m/px & 0.5\,\textmu m/px \\
\midrule
Pixel AUC & \best{0.955} & 0.745 & 0.881 \\
F1 & \best{0.882} & 0.676 & 0.839 \\
Per-image Dice & \best{0.799} & 0.349 & 0.536 \\
Flagged on unblurred tiles & 0.082 & 0.007 & 0.042 \\
\midrule
Dice, 24\px{} regions & \best{0.63} & -- & 0.15 \\
Dice, 48\px{} & \best{0.77} & -- & 0.23 \\
Dice, 96\px{} & \best{0.82} & -- & 0.68 \\
Dice, 192\px{} & \best{0.87} & -- & 0.78 \\
Dice, 384\px{} & 0.95 & -- & 0.94 \\
\bottomrule
\end{tabular}
\caption{Synthetic region benchmark. At the setting that favours GrandQC, the Dice difference is $+0.262$ $[+0.227,+0.302]$. Large regions tie; the advantage is on small ones. \bq{} flags more of the unblurred tiles than GrandQC at either setting ($+4.0$ points $[+1.0,+7.3]$ at 0.5\,\textmu m/px). Synthetic kernels favour \bq{}, whose calibration stage uses the same kernel families; the real-data test is SlideInspect in the main paper.}
\end{table}

\section{SlideInspect: further results}
\paragraph{Localisation at small scales.} The synthetic-region results in Sec.~S3 quantify the spatial-resolution limitation discussed in Sec.~9 of the main paper; the map is on a 16-pixel grid.

\paragraph{By stain, with sensitivity and precision.} \Cref{tab:sistain} gives the full comparison with the published numbers of SlideInspect's supervised model~\cite{scotto2026slideinspect}.

\begin{table}[h]
\centering\small
\setlength{\tabcolsep}{2.6pt}
\resizebox{\linewidth}{!}{%
\begin{tabular}{@{}lccccccc@{}}
\toprule
 & \multicolumn{4}{c}{\bq{}} & \multicolumn{3}{c}{SlideInspect (published)} \\
\cmidrule(lr){2-5}\cmidrule(l){6-8}
Stain ($n$ blurred) & Dice & Sens. & Prec. & Pooled & Dice & Sens. & Prec. \\
\midrule
All (56) & 0.644 & 0.630 & 0.765 & 0.783 & 0.677 & 0.751 & 0.617 \\
H\&E (35) & 0.672 & 0.662 & 0.746 & 0.795 & 0.697 & 0.725 & 0.672 \\
IHC (15) & 0.473 & 0.443 & 0.750 & 0.597 & 0.507 & 0.712 & 0.393 \\
PAS (2) & 0.940 & 0.996 & 0.894 & 0.956 & 0.906 & 0.987 & 0.837 \\
Trichrome (4) & 0.882 & 0.869 & 0.922 & 0.941 & 0.718 & 0.581 & 0.940 \\
\bottomrule
\end{tabular}
}
\caption{Per-slide means over slides with blur; ``Pooled'' is Dice over all pixels of all slides. The publication does not state how its Dice is averaged.}
\label{tab:sistain}
\end{table}

\paragraph{By extent of blur.} Per-slide Dice is 0.42 when blur covers under 2\% of the tissue (14 slides), 0.60 at 2--10\% (14), 0.73 at 10--30\% (21) and 0.94 above 30\% (7).

\paragraph{Input scale.} Running the same slides at different resampling factors (tiled inference, development subset) changes accuracy while the threshold expressed in micrometres varies less across scales (\cref{tab:scale}): the approximate stability of the physical threshold is specific to this development sweep. The final whole-slide local-mode evaluation (main paper, Tab.~2) uses 0.5 micrometres per pixel and selects 11.34 and 11.48 pixels in the two folds, rather than the development thresholds below.

\begin{table}[h]
\centering\small
\setlength{\tabcolsep}{4pt}
\begin{tabular}{@{}lcccc@{}}
\toprule
Input (\textmu m/px) & Dice & In-slide AUC & False flags & Threshold \\
\midrule
1.0 & 0.630 & 0.956 & 0.39\% & 8.5\,\textmu m \\
0.67 & 0.666 & 0.960 & 0.12\% & 7.5\,\textmu m \\
0.5 & 0.667 & 0.960 & 0.07\% & 7.6\,\textmu m \\
0.33 & 0.636 & 0.961 & 0.02\% & 7.5\,\textmu m \\
0.25 & 0.605 & 0.960 & 0.01\% & 7.4\,\textmu m \\
\bottomrule
\end{tabular}
\caption{SlideInspect input-scale sweep. Slides are natively 2\,\textmu m/px, so all rows are upsampled; the dependence of Dice on scale is a weakness of the model, not added information.}
\label{tab:scale}
\end{table}

\paragraph{Visual audit.} GrandQC's largest errors are over-flagging of whole unannotated slides or tissue compartments. \bq{}'s largest misses are mild defocus over a whole region, which reads about twice the slide's clean tissue but stays under the global threshold. Visual inspection suggests that some of \bq{}'s false flags are blur not marked in the reference annotation.

\section{Blur-region detection}
\begin{table}[h]
\centering\small
\setlength{\tabcolsep}{3.2pt}
\begin{tabular}{@{}llccc@{}}
\toprule
Set & Method & MAE $\downarrow$ & $F_\beta$ $\uparrow$ & IoU $\uparrow$ \\
\midrule
\multirow{3}{*}{CUHK~\cite{shi2014cuhk} (100)} & D-DFFNet (sup.) & \best{0.035} & \best{0.974} & \best{0.952} \\
 & LBP~\cite{yi2016lbp} & 0.154 & 0.917 & 0.755 \\
 & \bq{} & 0.073 & 0.941 & 0.900 \\
\midrule
\multirow{3}{*}{DUT~\cite{zhao2018dut} (500)} & D-DFFNet (sup.) & \best{0.070} & \best{0.939} & \best{0.906} \\
 & LBP & 0.199 & 0.873 & 0.783 \\
 & \bq{} & 0.108 & 0.928 & 0.851 \\
\midrule
\multirow{3}{*}{EBD~\cite{jin2023ddffnet} (1605)} & D-DFFNet (sup.) & 0.084 & \best{0.826} & 0.882 \\
 & LBP & 0.334 & 0.705 & 0.611 \\
 & \bq{} & \best{0.059} & 0.807 & \best{0.910} \\
\bottomrule
\end{tabular}
\caption{\textbf{Blur-region detection without detection training.} \bq{}'s mask is its map above one threshold per dataset (CUHK: fitted on the 604 CUHK training images; DUT, EBD: two-fold). LBP numbers are published values. Threshold-free pixel AUC favours \bq{} on all three sets (0.977 / 0.955 / 0.985 vs.\ 0.964 / 0.931 / 0.928), although D-DFFNet's near-binary outputs depress its AUC.}
\label{tab:detect}
\end{table}

\paragraph{Confidence intervals.} Paired image-bootstrap differences against D-DFFNet~\cite{jin2023ddffnet} (ours minus theirs): CUHK MAE $[+0.027,+0.050]$, IoU $[-0.065,-0.036]$; DUT MAE $[+0.030,+0.047]$, IoU $[-0.067,-0.045]$; EBD MAE $[-0.034,-0.016]$, IoU $[+0.017,+0.041]$. On the 300 wide depth-of-field EBD images, MAE is 0.036 vs.\ 0.285 and IoU 0.778 vs.\ 0.335; on the 1{,}305 shallow ones D-DFFNet is ahead (IoU 0.952 vs.\ 0.915).

\paragraph{Thresholds follow each dataset's annotation.} The three sets were masked by different annotators, at different image sizes, with no shared definition of how much blur counts as blurred, so one level is not expected to serve all three. The best thresholds are 3.74\px{} (CUHK, 640\px{} wide), 4.82\px{} (DUT, 320) and 6.45\px{} (EBD, about 1{,}558). Applying CUHK's threshold elsewhere gives F$_\beta$ 0.899 on DUT and 0.724 on EBD unscaled, or 0.758 and 0.748 scaled by image width, against 0.928 and 0.807 fitted.

\paragraph{SYNDOF.} On the 1{,}000 synthetic defocus images of SYNDOF~\cite{lee2019dmenet}, \bq{} has MAE 0.138 (in units of $\sigma/7$), Spearman 0.926 and reads 24\% low. No released baseline outputs exist for comparison.

\section{Training ablations}
The released corpus (main paper, Sec.~3.4) comprises 6{,}778 videos captured at 2704$\times$1520 and 240 fps, cut into 13{,}870 clips, yielding 194{,}999 densely labelled images. ABME inserts 1, 3 or 7 intermediate frames according to motion, and SEA-RAFT flow supplies the path-length supervision. The final model uses a DINOv3 ViT-L/16 encoder with a DPT head, 25 epochs of Stage 1 training and 500 steps of Stage 2 calibration.
\label{sec:abl}
All variants below share the architecture and are compared on one development measurement: out-of-focus detection on a 133-slide subset of SlideInspect (all 56 slides with blur plus 77 clean ones), tiled inference at 0.5\,\textmu m/px, lenient cell scoring, two-fold threshold. This subset overlaps the 441-slide evaluation set of the main paper and was used to choose between variants. These are development results, not an independent test of model selection; the SlideInspect reference constants also use 32 unlabelled benchmark tiles (main paper, Sec.~3.3). No benchmark images or labels are used for gradient-based training. Two seeds of the same configuration differ by up to 0.03 Dice and 0.01 F1 (rows marked $\ddagger$), so smaller differences are not meaningful.

\begin{table}[h]
\centering\small
\setlength{\tabcolsep}{3pt}
\resizebox{\linewidth}{!}{%
\begin{tabular}{@{}lcccc@{}}
\toprule
Variant (steps) & F1 & Dice & In-slide & FF\,\% \\
\midrule
\multicolumn{5}{@{}l}{\emph{Stages}} \\
Stage 1 only (motion blur) & 0.670 & 0.620 & 0.952 & 0.43 \\
+ Stage 2, 500 steps (\bq{}) & \best{0.824} & \best{0.681} & 0.959 & 0.05 \\
+ Stage 2, 1500 & 0.809 & 0.626 & 0.960 & 0.02 \\
+ Stage 2, 3000 & 0.801 & 0.624 & \best{0.961} & 0.02 \\
\midrule
\multicolumn{5}{@{}l}{\emph{Training order}} \\
Stage 2 without Stage 1 (2000) & 0.773 & 0.655 & 0.956 & 0.08 \\
Stage 2 without Stage 1 (4000) & 0.761 & 0.624 & 0.954 & 0.07 \\
Single stage, labels only (4000) & 0.762 & 0.588 & 0.956 & 0.04 \\
Single stage, labels + relative (4000) & 0.760 & 0.567 & 0.955 & 0.03 \\
Single stage, best of loss sweep (4000) & 0.757 & 0.592 & 0.956 & 0.05 \\
Single stage, longer (12000) & 0.766 & 0.561 & 0.948 & 0.03 \\
Stage 1 $\rightarrow$ joint streams, relative (500) & 0.812 & 0.665 & 0.956 & 0.09 \\
Stage 1 $\rightarrow$ joint streams, relative (2000) & 0.812 & 0.617 & 0.957 & 0.03 \\
Stage 1 $\rightarrow$ Stage 2 $\rightarrow$ joint, relative (500) & 0.816 & 0.640 & 0.956 & 0.02 \\
\midrule
\multicolumn{5}{@{}l}{\emph{Stage-2 augmentations (relative formulation, 1000 steps)}} \\
All augmentations$^\ddagger$ & 0.741 & 0.622 & 0.951 & 0.18 \\
All augmentations, second seed$^\ddagger$ & 0.740 & 0.594 & 0.953 & 0.08 \\
No colour augmentation & 0.744 & 0.644 & 0.956 & 0.12 \\
Stain augmentation only & 0.672 & 0.562 & 0.944 & 0.22 \\
No photometric-invariance pairs & 0.712 & 0.603 & 0.944 & 0.19 \\
\bottomrule
\end{tabular}
}
\caption{Training ablations on the SlideInspect development subset. ``Single stage'' trains from pretrained DINOv3 on motion-blur and microscopy streams together. ``Relative'' adds pairwise ordering losses within and across images and a context-consistency term to the re-blur loss. FF: tissue flagged on clean slides.}
\label{tab:abl}
\end{table}

\paragraph{Findings.} (i) The calibration stage is the largest single effect: it lifts F1 from 0.670 to 0.824 and cuts false flags on clean slides by a factor of eight, while within-slide ranking barely moves (0.952 to 0.959). This is the same pattern as in the main paper's comparison with classical measures: what improves is the transferability of the threshold, not the ordering. (ii) Calibration saturates early: 1500 and 3000 steps are no better than 500. (iii) Order matters. Training everything in a single stage, with or without the relative losses and with any loss weighting we tried, stays near F1 0.76; so does calibration applied directly to DINOv3 without Stage 1. The joint-stream training-order variants that begin from the Stage-1 model reach approximately 0.81--0.82. (iv) Richer loss formulations and extra augmentations did not help beyond the simple recipe; removing the photometric-invariance pairs hurts.

\paragraph{Label audit.} Stage-1 labels are optical-flow path lengths, whereas $s$ is defined by a second moment; the two coincide only for straight, evenly exposed streaks. On 300 of 3{,}889 training windows available for this audit (every 13th; distinct from the full release of 13{,}870 clips and 194{,}999 labelled images) we recomputed the flows with the preprocessing settings, reproduced the stored labels (relative difference $5\times10^{-5}$), followed each centre-frame pixel through the exposure by sampling every flow at the advected position, and computed $\sqrt{12}$ times the RMS radius of the resulting time-uniform piecewise-linear path. Over $8.8\times10^{7}$ pixel--exposure pairs with a label of at least 2\px{}, the ratio of this width to the label has median 0.997 (5th--95th percentile 0.76--1.05); 87\% of the audited pixel--exposure pairs lie within 10\% and 94\% within 20\% of one, and 0.3\% fall below one half. Pooled, the correlation is 0.995 and the slope through the origin 0.994. Disagreement is mostly downward (curved or reversing paths are shorter in second moment than in length) and grows with exposure: at the shortest exposure 99\% of pixels are within 10\%, at the longest 77\%, where the 5th percentile of the ratio is 0.64. Summing flow vectors at the fixed pixel instead of tracking changes none of these figures by more than 0.01. The audit uses the same flow fields as the labels, so it measures the path-length approximation only, not flow error, occlusion or blur already present in the source frames.

\paragraph{Stage 1.} With the encoder frozen, the motion-blur test error is 1.46\px{} MAE; a trimmed loss that drops the worst 10\% of pixels does not help (1.48). Unfreezing the encoder reaches 1.14 (best epoch 1.12). Adding a feature-alignment loss to the pretrained encoder (1.16 at its last evaluated epoch) or a multi-scale gradient loss (1.42) gave no gain; these two runs and the unfrozen run were cut short by a node failure at different epochs, so the comparison among the three is indicative only.

\paragraph{Variants not adopted.} Adding JPEG compression and faint-halo kernels to Stage 2 fixed the two targeted blind spots (3\px{} blur under JPEG read as 3.1 instead of 1.6\px{}) but lowered audited TCGA@Focus AUC by 0.013 $[-0.024,-0.002]$ with 24 false alarms instead of 1. Layered foreground objects in Stage 2 lowered FocusPath SRCC by about 0.01. A further stage on real FocusPath z-stacks, with slides held out, did not improve held-out SRCC (0.879 / 0.835 / 0.906 before, 0.871 / 0.832 / 0.900 after). A per-pixel normalisation in the head matched the losses of the default but was less stable.

\paragraph{Local inference.} On the same subset under strict scoring, local inference changes little relative to tiled inference with global attention (F1 0.820 vs.\ 0.815, Dice 0.667 vs.\ 0.661). Fine-tuning Stage 2 in local mode instead of applying locality only at inference gave Dice 0.675 and 0.646 for two seeds, i.e.\ no reliable gain. Readings are stable under the choice of radius: shifting the tile grid changes readings by 0.82\% at radius 32 tokens, against 3.5\% for tiled global attention.

\paragraph{Reference constants and benchmarks.} Effects of each choice on the other benchmarks: Stage 2 moves RTF MAE from 0.106 to 0.050 and FocusPath SRCC from 0.839 to 0.876; local inference moves CUHK IoU from 0.885 to 0.900 and leaves EBD unchanged; using microscopy instead of COCO reference constants on photographs raises RTF MAE to 0.080 (readings 21--26\% high) and changes no DPDD AUC by more than 0.01.

\section{Blur tolerance on z-stacks: per-slide results}
The primary analysis in the main paper includes 762{,}861 tiles with a reference reading below 10\px{} across sixteen slides (6.1M non-reference tile z-levels). The six in-focus-dominant slides (at least 60\% of tiles meeting the reference criterion) provide 3.6M tile z-levels for calibration; the other ten provide 2.5M for held-out evaluation. The mean AUC over all sixteen is 0.847 [0.789, 0.885] for \bq{} and 0.602 for FocusLiteNN (mean lead $+0.245$ [0.203, 0.291]); over the six calibration slides the corresponding means are 0.885 and 0.677. The all-tile results below are a separate sensitivity analysis.
\begin{table}[h]
\centering\small
\setlength{\tabcolsep}{2.5pt}
\begin{tabular}{@{}lcccccccc@{}}
\toprule
 & & \multicolumn{2}{c}{10\% budget} & \multicolumn{3}{c}{20\% budget} & \multicolumn{2}{c}{Credibility} \\
\cmidrule(lr){3-4}\cmidrule(lr){5-7}\cmidrule(l){8-9}
Slide & Floor & px & drift & px & drift & kept & pred. & obs. \\
\midrule
1 & 0.301 & 10.4 & 0.142 & 12.1 & 0.223 & 0.58 & 0.470 & 0.508 \\
2 & 0.292 & 10.3 & 0.116 & 12.0 & 0.208 & 0.52 & 0.500 & 0.535 \\
3 & 0.247 & 10.1 & 0.074 & 11.8 & 0.153 & 0.48 & 0.545 & 0.549 \\
4 & 0.237 & 10.3 & 0.152 & 12.1 & 0.256 & 0.37 & 0.622 & 0.651 \\
5 & 0.262 & 10.2 & 0.075 & 12.0 & 0.213 & 0.49 & 0.543 & 0.461 \\
6 & 0.301 & 10.1 & 0.048 & 12.0 & 0.191 & 0.68 & 0.420 & 0.336 \\
\bottomrule
\end{tabular}
\caption{Leave-one-slide-out results for UNI2-h, on tiles whose reference reads under 10\px{}. Floor: the slide's drift noise floor (from tiles with a sharp reference). px: threshold chosen on the other five slides; drift: realised drifted share among the held-out slide's kept tiles; kept: its coverage. Credibility: drifted share predicted by the other slides' tolerance curve vs.\ observed.}
\end{table}

\begin{table}[h]
\centering\small
\setlength{\tabcolsep}{2.6pt}
\resizebox{\linewidth}{!}{%
\begin{tabular}{@{}lrcccccccc@{}}
\toprule
 & & \multicolumn{3}{c}{Never $<10$\px{} (\%)} & $<12$ & \multicolumn{4}{c}{Covered after $k$ planes (\%)} \\
\cmidrule(lr){3-5}\cmidrule(l){7-10}
Slide & Tiles & both & ch.\,1 & ch.\,2 & both & 1 & 3 & 6 & 9 \\
\midrule
1$^*$ & 122{,}201 & 5 & 5 & 7 & 1 & 26 & 58 & 81 & 95 \\
2$^*$ & 91{,}052 & 8 & 7 & 8 & 4 & 49 & 72 & 90 & 92 \\
3$^*$ & 92{,}888 & 12 & 8 & 19 & 4 & 33 & 43 & 86 & 88 \\
4$^*$ & 72{,}643 & 19 & 14 & 20 & 4 & 39 & 80 & 81 & 81 \\
5$^*$ & 87{,}975 & 30 & 12 & 12 & 1 & 39 & 46 & 70 & 70 \\
6$^*$ & 73{,}463 & 31 & 23 & 33 & 17 & 1 & 16 & 16 & 69 \\
7 & 149{,}490 & 49 & 27 & 54 & 23 & 13 & 31 & 51 & 51 \\
8 & 79{,}234 & 52 & 22 & 24 & 12 & 13 & 27 & 37 & 48 \\
9 & 46{,}412 & 57 & 67 & 43 & 33 & 4 & 42 & 43 & 43 \\
10 & 93{,}066 & 64 & 66 & 34 & 32 & 7 & 9 & 20 & 36 \\
11 & 115{,}419 & 71 & 41 & 31 & 26 & 21 & 25 & 28 & 29 \\
12 & 114{,}212 & 72 & 58 & 54 & 51 & 25 & 26 & 28 & 28 \\
13 & 92{,}908 & 77 & 51 & 41 & 33 & 18 & 22 & 23 & 23 \\
14 & 86{,}588 & 79 & 81 & 39 & 49 & 16 & 18 & 20 & 21 \\
15 & 92{,}699 & 80 & 79 & 58 & 69 & 18 & 19 & 20 & 20 \\
16 & 103{,}890 & 83 & 78 & 60 & 65 & 12 & 15 & 17 & 17 \\
\bottomrule
\end{tabular}
}
\caption{What nine focal planes captured, per slide (numbered as in the main paper's coverage figure, which differs from the numbering of the six slides in the tolerance tables; $^*$in-focus-dominant slides used for the tolerance curve). ``Both'': the combined two-channel reading used in the main analysis; ch.: one channel alone. Tile selection is by brightness and includes some background (see below).}
\end{table}

\paragraph{Tile selection.} Tiles in the z-stack study were selected with a brightness threshold rather than a tissue segmentation, so some contain bright mounting medium or background; these textureless tiles may affect the absolute AUCs and coverage figures we report, and we did not measure how much they change the gap between scores.

\paragraph{Noise floor: sample.} The noise floor of a slide is computed from the tile z-levels whose \bq{} reading is within 1\px{} of their tile's reference (the reference itself excluded). Only tiles whose reference reads under 10\px{} enter the floor. On the six slides, such z-levels exist for 84\% of those tiles (70--97\% per slide): 379{,}929 tiles and 1.07M z-levels in all, and at least 70{,}000 z-levels on every slide (196{,}597, 184{,}579, 318{,}361, 70{,}624, 110{,}034 and 189{,}250 for slides 1--6 of Tab.~3 of the main paper).

\paragraph{Statistics.} Statistics in the tolerance study are means of per-slide values; intervals come from a two-level bootstrap that resamples slides and then $8\times8$-tile blocks within each slide.

\paragraph{DMENet on the fluorescence stacks.} DMENet is the released learned defocus estimator compared on RTF in the main paper, so we also tested it as a drift predictor. We ran the released checkpoint on two strips of each of the six slides (twelve strips, 1.39M tile z-levels with a sharp reference), on the same brightfield-like rendering that UNI2-h sees, one 256-pixel tile at a time at 0.5\,\textmu m per pixel, and summarised its blur map per tile by the mean (the median and the 90th percentile were also tried). Labels and noise floors are those of the main paper. \Cref{tab:dmetol} compares all scores on these twelve strips. DMENet's mean AUC is 0.664 (0.658 with the median, 0.630 with the 90th percentile) against 0.873 for \bq{}, close to FocusLiteNN (0.680). \bq{} leads DMENet on each slide by $+0.113$ to $+0.289$, measured against the best of DMENet's three summaries on that slide, with every interval above zero (block bootstrap within the slide).

\begin{table}[h]
\centering\small
\setlength{\tabcolsep}{2.6pt}
\begin{tabular}{@{}lccccccc@{}}
\toprule
Slide & \bq{} & DMENet & FL & FL\,2$\times$ & SML & HQC & Ten. \\
\midrule
1 & \best{0.893} & 0.711 & 0.720 & 0.690 & 0.607 & 0.603 & 0.527 \\
2 & \best{0.913} & 0.800 & 0.792 & 0.674 & 0.826 & 0.835 & 0.757 \\
3 & \best{0.943} & 0.696 & 0.693 & 0.642 & 0.528 & 0.621 & 0.437 \\
4 & \best{0.882} & 0.724 & 0.716 & 0.703 & 0.534 & 0.549 & 0.485 \\
5 & \best{0.793} & 0.537 & 0.545 & 0.504 & 0.524 & 0.484 & 0.440 \\
6 & \best{0.817} & 0.518 & 0.614 & 0.564 & 0.689 & 0.624 & 0.608 \\
\midrule
Mean & \best{0.873} & 0.664 & 0.680 & 0.630 & 0.618 & 0.619 & 0.542 \\
\bottomrule
\end{tabular}
\caption{AUC for predicting UNI2-h feature drift on the twelve strips (two per slide) on which DMENet was run; tile z-levels with a sharp reference. Slides numbered as in Tab.~3 of the main paper. DMENet: mean of its blur map over the tile. FL: FocusLiteNN; HQC: HistoQC blur score; Ten.: Tenengrad.}
\label{tab:dmetol}
\end{table}

\paragraph{All tiles.} The main paper evaluates the tiles whose reference plane reads under 10\px{} (69--95\% of each of the six slides' tiles), because a tile that no plane captured sharply has a blurred reference and its drift from that reference is small whatever its blur. \Cref{tab:tolall} repeats the drift-prediction table on all tiles of the six slides (4.3M tile z-levels, 29--54\% drifted; noise floor computed over all tiles, as in an earlier version of the analysis; a tile z-level is one tile captured with the sensor at one z distance, as in the main paper). \bq{}'s mean AUC is 0.796 $[0.735, 0.863]$ against 0.639 for the best other score, a lead of $+0.157$ $[+0.123,+0.194]$, with per-slide leads of $+0.105$ to $+0.211$, all intervals above zero. The 20\% operating point is 12.1\px{} $[11.4, 12.5]$ (48\% kept) and the 10\% point 10.1\px{} $[9.2, 10.6]$; held-out thresholds are 11.8--12.2\px{} with realised drifted shares of 0.15--0.22 on five slides and 0.28 on the sixth; keeping the sharpest half leaves 22\% drifted with \bq{}, 37\% with FocusLiteNN, 44\% with SML and 54\% with Tenengrad from a base rate of 46\%; and the tolerance curve of five slides predicts the drifted share of the sixth within 0.08 on five slides (0.69 vs.\ 0.78 on the other).

\begin{table}[h]
\centering\small
\setlength{\tabcolsep}{3.4pt}
\begin{tabular}{@{}lcccccc@{}}
\toprule
Slide & \bq{} & FL & FL\,2$\times$ & SML & HQC & Ten. \\
\midrule
1 & \best{0.840} & 0.712 & 0.734 & 0.568 & 0.535 & 0.401 \\
2 & \best{0.850} & 0.731 & 0.700 & 0.658 & 0.667 & 0.484 \\
3 & \best{0.927} & 0.716 & 0.702 & 0.608 & 0.652 & 0.455 \\
4 & \best{0.716} & 0.566 & 0.586 & 0.302 & 0.304 & 0.240 \\
5 & \best{0.725} & 0.505 & 0.518 & 0.472 & 0.342 & 0.307 \\
6 & \best{0.719} & 0.590 & 0.594 & 0.611 & 0.529 & 0.448 \\
\midrule
Mean & \best{0.796} & 0.637 & 0.639 & 0.537 & 0.505 & 0.389 \\
\bottomrule
\end{tabular}
\caption{AUC for predicting UNI2-h feature drift on all tiles, including those with no sharp reference (compare Tab.~3 of the main paper). FL: FocusLiteNN; HQC: HistoQC blur score; Ten.: Tenengrad.}
\label{tab:tolall}
\end{table}

\paragraph{The ten other slides.} On ten of the sixteen slides fewer than 60\% of tiles have a reference under 10\px{}. They enter the ranking results of the main paper (the 16-slide means) and serve as held-out slides for the thresholds and tolerance curve fitted on the six; nothing is fitted on them. On their tiles with a sharp reference (17--51\% of each slide; 309{,}793 tiles, 2.5M tile z-levels), labels are defined exactly as for the six slides. \Cref{tab:excl} gives the AUCs. \bq{}'s mean AUC is 0.823 $[0.762, 0.878]$ against 0.557 $[0.493, 0.616]$ for the best other score, a lead of $+0.266$ $[+0.196,+0.332]$ (two-level bootstrap), and \bq{} leads the best other score on each of the ten slides ($+0.074$ to $+0.451$, every per-slide interval above zero). Keeping the sharpest half of the tile z-levels leaves 18\% drifted with \bq{} against 30--36\% with the other scores, from a base rate of 32\%.

\paragraph{Why few z-levels drift on six of them.} The share of drifted tile z-levels varies far more than on the six slides (6\% to 83\%), and on six of the ten it is below 20\%. The low drift rates are consistent with the narrow range of blur readings on these tiles. On those six slides the tiles that reached focus have nearly flat stacks: their other eight z-levels read a median of 8.1--9.4\px{}, and only 1--12\% read above 12\px{}, against 10.8--12.0\px{} and 31--51\% on the in-focus slides we checked. When a z-level on them does read above 15\px{}, 50--100\% of such z-levels drift, as on the in-focus slides. These are not background tiles: their tissue fraction and the sharpness of their reference match the other tiles of the slide. We have not established why the stacks are flat; a narrower focal range relative to the tissue, or tissue that stays in focus over more depth, would both produce it.

\paragraph{Thresholds of the six slides on the ten.} Thresholds are fitted only on the six in-focus-dominant slides. The 20\% budget yields 12.0\px{} (95\% CI [11.6, 12.4]; 52\% kept), and the 10\% budget yields 10.2\px{} (95\% CI [9.7, 10.6]). We apply these thresholds unchanged to the ten held-out slides. On six, the drifted share is below 20\% even before filtering, so the 20\% test is informative on the four with high drift (39--83\%). On those four, the 12.0\px{} threshold leaves 10\%, 10\%, 11\% and 14\% drifted among the retained tile z-levels (main paper, Sec.~6). These figures use the final sharp-reference protocol. The realised drifted share is at most six percentage points above the budget in all six leave-one-slide-out cases, and below budget in all four informative held-out cases.

\begin{table}[h]
\centering\small
\setlength{\tabcolsep}{1.9pt}
\begin{tabular}{@{}lcccccccc@{}}
\toprule
Slide & Sharp & Drift. & \bq{} & FL & FL\,2$\times$ & SML & HQC & Ten. \\
\midrule
7 & 51 & 83 & \best{0.885} & 0.607 & 0.530 & 0.565 & 0.473 & 0.430 \\
8 & 48 & 39 & \best{0.889} & 0.583 & 0.580 & 0.580 & 0.418 & 0.369 \\
9 & 43 & 80 & \best{0.867} & 0.497 & 0.546 & 0.334 & 0.364 & 0.283 \\
10 & 36 & 55 & \best{0.942} & 0.579 & 0.533 & 0.636 & 0.772 & 0.428 \\
11 & 29 & 12 & \best{0.756} & 0.494 & 0.523 & 0.476 & 0.379 & 0.457 \\
12 & 28 & 8 & \best{0.759} & 0.662 & 0.654 & 0.668 & 0.642 & 0.612 \\
13 & 23 & 18 & \best{0.922} & 0.724 & 0.741 & 0.659 & 0.710 & 0.397 \\
14 & 21 & 12 & \best{0.821} & 0.367 & 0.370 & 0.270 & 0.276 & 0.237 \\
15 & 20 & 6 & \best{0.630} & 0.546 & 0.533 & 0.507 & 0.404 & 0.556 \\
16 & 17 & 10 & \best{0.763} & 0.513 & 0.525 & 0.502 & 0.428 & 0.499 \\
\midrule
Mean & & & \best{0.823} & 0.557 & 0.553 & 0.520 & 0.487 & 0.427 \\
\bottomrule
\end{tabular}
\caption{The ten slides on which fewer than 60\% of tiles have a sharp reference: AUC for predicting UNI2-h feature drift on the tiles whose reference reads under 10\px{}. Slides are numbered as in the coverage table above. Sharp: share of the slide's tiles with such a reference (\%); Drift.: share of evaluated tile z-levels that are drifted (\%). FL: FocusLiteNN; HQC: HistoQC blur score; Ten.: Tenengrad.}
\label{tab:excl}
\end{table}

\paragraph{Choice of reference.} In the main paper the reference plane of a tile is the one \bq{} reads as sharpest, which could favour \bq{}. Choosing it by highest Tenengrad instead (noise floor and drift label recomputed against that reference) changes little: the all-tile mean AUC over the six slides is 0.794 for \bq{} against 0.643 for the best alternative (FocusLiteNN), compared with 0.796 and 0.639 above, and \bq{} leads the best other score on every slide ($+0.096$ to $+0.220$; point estimates, no bootstrap). This sensitivity analysis uses the six-slide all-tile protocol, not the primary sixteen-slide sharp-reference analysis. It changes the two mean AUCs by less than 0.005 but does not establish independence of the primary drift label from BlurQuery. The ten other slides appear in the coverage table above and in \cref{tab:excl}; thresholds and tolerance curves are fitted on the six and tested on them.

\begin{figure*}[t]
\centering
\includegraphics[width=\linewidth]{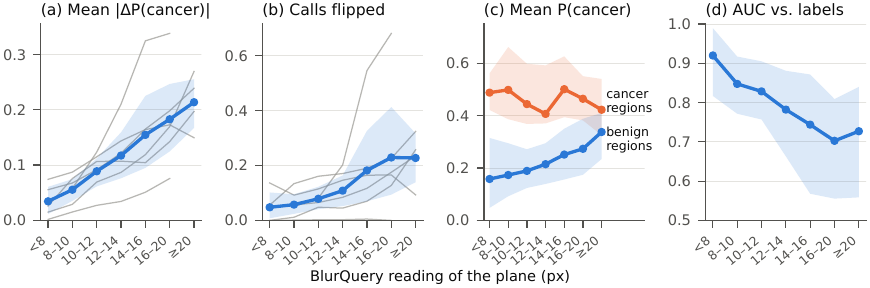}
\caption{\textbf{P(cancer) against the \bq{} reading} (six slides, 2{,}387 regions, 21{,}483 region--plane predictions; UNI2-h features, heads trained without the slide's patient). The reading of a region on a plane is the median over its tiles. (a) Mean absolute change in P(cancer) from the region's in-focus prediction and (b) share of calls that differ from it at a 0.5 threshold; grey: single slides, blue: mean over slides with 95\% CI (bootstrap over slides, then regions). (c) Mean P(cancer) of benign- and cancer-labelled regions. (d) AUC of P(cancer) against the labels within each bin. In (c) and (d) the bins hold different regions, and only the five slides with cancer regions enter the cancer curve and the AUC.}
\label{fig:pcancer}
\end{figure*}

\paragraph{P(cancer) against blur.} \Cref{fig:pcancer} relates the classifier's output to the blur reading directly. A region's in-focus prediction is computed from its tiles' sharpest planes as chosen by SML, so the reference does not depend on \bq{}; choosing them by \bq{} changes no value below by more than 0.01. The mean absolute change in P(cancer) rises across the reported blur bins: 0.035 $[0.012,0.061]$ below 8\px{}, 0.089 $[0.062,0.112]$ at 10--12\px{}, 0.117 $[0.076,0.159]$ at 12--14\px{}, 0.183 $[0.125,0.247]$ at 16--20\px{} and 0.214 $[0.167,0.255]$ above 20\px{}. The rank correlation between reading and change is positive on each slide (0.30 to 0.71). Flipped calls rise from 4.8\% $[0.8,10.2]$ to 22.7\% $[13.9,31.7]$. The change is not symmetric: mean P(cancer) on benign-labelled regions rises from 0.16 to 0.34 while on cancer-labelled regions it stays between 0.41 and 0.50, so on these six slides blur mainly produces false positives; on the ten other slides it mainly loses cancer regions (below). The AUC within a bin falls from 0.920 $[0.817,0.990]$ to 0.727 $[0.559,0.840]$; this last comparison is across different regions and slides per bin and is less controlled than (a) and (b), which compare each region with itself. One slide has no cancer-labelled region and three have 24 or fewer, so the cancer curve rests mostly on two slides of one patient.

\paragraph{P(cancer) on the ten other slides.} The same analysis on the ten other slides (3{,}943 regions, 35{,}487 region--plane predictions; only 135 of them read below 8\px{}) agrees in direction and differs in size. The mean absolute change in P(cancer) rises from 0.017 $[0.009,0.026]$ at 8--10\px{} to 0.043 $[0.024,0.066]$ at 12--14\px{}, 0.075 $[0.052,0.101]$ at 16--20\px{} and 0.100 $[0.073,0.129]$ above 20\px{}, and the rank correlation between reading and change is positive on each of the ten slides (0.18 to 0.73). Flipped calls rise from 1.8\% $[0.1,5.1]$ to 7.8\% $[1.9,15.2]$. These changes are about half those of the six slides. One reason is built into the measurement: on these slides most tiles have no sharp plane, so the ``in-focus'' prediction a region is compared with is itself made from blurred tiles. The error takes the other direction here. Mean P(cancer) on benign-labelled regions rises only from 0.10 to 0.18, while on cancer-labelled regions it falls from 0.45 $[0.40,0.50]$ at 8--10\px{} to 0.28 $[0.11,0.49]$ above 20\px{}, and the share of cancer regions called positive falls from 36\% to between 11\% and 20\% in the bins above 12\px{}: here blur mainly loses cancer regions. The AUC within a bin falls from 0.902 $[0.770,0.979]$ at 8--10\px{} to 0.694 $[0.569,0.819]$ above 20\px{}. Five of the ten slides have no cancer-labelled region and 90 of the 156 cancer regions come from one slide, so the cancer curve again rests on few slides. Over all sixteen slides (6{,}330 regions, 56{,}970 predictions) the mean absolute change rises from 0.031 $[0.010,0.051]$ below 8\px{} to 0.133 $[0.099,0.172]$ above 20\px{}, flipped calls from 3.4\% to 12.0\%, benign P(cancer) from 0.15 to 0.23, cancer P(cancer) falls from 0.49 to 0.35, and the AUC within a bin falls from 0.920 $[0.816,0.992]$ to 0.709 $[0.603,0.793]$; the rank correlation is positive on all sixteen. These associations suggest degradation in both directions, false alarms on benign tissue and missed cancer; the dominant pattern differs between slides.

\paragraph{Credibility map in P(cancer): held-out slides.} The curve $g(s)$ of the main paper is the mean absolute change in P(cancer) (in-focus reference chosen by SML) in 1\px{} bins of the region reading from 7 to 20\px{}, with wider bins outside, filled from neighbours where a bin has fewer than 50 pairs and made monotone. \Cref{tab:credpc} applies the curve of five slides to the sixth. The prediction orders regions on every slide, but its level is off by a factor of two on slide 5 and of four on slide 6, which has no cancer-labelled region and whose calls almost never change. The predicted share of flipped calls is no better (0.09 predicted against 0.27 observed on slide 5, 0.11 against 0.00 on slide 6). With the reference chosen by \bq{} instead, the slide means change by at most 0.013.

\begin{table}[h]
\centering\small
\setlength{\tabcolsep}{3.5pt}
\begin{tabular}{@{}lrcccccc@{}}
\toprule
 & & \multicolumn{2}{c}{Slide mean} & & \multicolumn{3}{c}{Observed, by tercile} \\
\cmidrule(lr){3-4}\cmidrule(l){6-8}
Slide & Regions & pred. & obs. & $\rho$ & low & mid & high \\
\midrule
1 & 432 & 0.116 & 0.127 & 0.29 & 0.086 & 0.126 & 0.163 \\
2 & 427 & 0.116 & 0.129 & 0.49 & 0.066 & 0.114 & 0.208 \\
3 & 490 & 0.131 & 0.127 & 0.70 & 0.028 & 0.086 & 0.231 \\
4 & 336 & 0.150 & 0.123 & 0.31 & 0.083 & 0.106 & 0.161 \\
5 & 310 & 0.094 & 0.198 & 0.59 & 0.080 & 0.159 & 0.302 \\
6 & 392 & 0.112 & 0.029 & 0.48 & 0.015 & 0.027 & 0.042 \\
\bottomrule
\end{tabular}
\caption{Expected change in P(cancer) predicted for each held-out slide from the other five, over its region--plane pairs (nine planes per region). $\rho$: rank correlation between predicted and observed change; terciles are of the prediction within the slide.}
\label{tab:credpc}
\end{table}

\section{Blur tolerance on two further microscopes}
\label{sec:scanners}
To test whether the tolerance result depends on the scanner of the main study (microscope A), we ran the same drift protocol on focus stacks from two other fluorescence microscopes. None of these data were used to develop \bq{} or to choose any setting, and every scan we processed from these two microscopes is reported.

\paragraph{Data.} \emph{Microscope B}: structured-illumination images of skin excisions in two excitation channels, fields recorded at five stage positions ($-30$ to $+10$\,\textmu m in 10\,\textmu m steps); four slides, 8{,}189 tissue tiles. \emph{Microscope C}: prostate needle biopsies scanned three times as whole specimens at nominal focus and $\pm30$\,\textmu m, available as brightfield-like renderings; five cases, 12{,}573 tiles. A sixth case of C could not be read and is not included.

\paragraph{Protocol and differences from the main study.} All images are resampled to 0.5\,\textmu m/px and cut into 256\px{} tiles (the same tissue area as the 183-pixel tiles of microscope A, so a reading of $s$ pixels on A corresponds to $1.4s$ here). For B each plane is registered to the nominal plane by Pearson correlation and converted to a brightfield-like rendering with normalisation constants taken from the nominal plane; for C, whose planes are separate scans, each tile is located in the other two scans by Pearson correlation and kept if the correlation is at least 0.4 in both (about 80\% of tiles). The reference plane, drift and scores are as in the main paper; HistoQC is omitted because it needs whole-slide context, and no classifier heads exist for these tissues. A tile z-level is drifted if its drift exceeds 0.267, a fixed reference value obtained by averaging the six noise floors of microscope A under the earlier all-tile protocol (the final sharp-reference protocol gives 0.273), so the fixed cutoff is not estimated from these small stacks; we also report results against each microscope's own floor. The inclusion rule of the main paper (at least 60\% of tiles with a reference under 10 native pixels, 14\px{} here) was applied to these scans after the fact; all of them meet it. Intervals resample fields (2048-pixel blocks for C).

\begin{table*}[t]
\centering\small
\setlength{\tabcolsep}{5pt}
\begin{tabular}{@{}llrcccccccl@{}}
\toprule
 & Scan & Tiles & Floor & Drifted & \bq{} & FL & FL\,2$\times$ & SML & Ten. & Lead [95\% CI] \\
\midrule
B & 1 & 2{,}967 & 0.26 & 0.36 & \best{0.866} & 0.793 & 0.768 & 0.810 & 0.721 & $+0.056$ $[+0.024,+0.086]$ \\
 & 2 & 2{,}028 & 0.27 & 0.35 & \best{0.883} & 0.792 & 0.806 & 0.803 & 0.675 & $+0.076$ $[+0.060,+0.094]$ \\
 & 3 & 1{,}733 & 0.28 & 0.40 & \best{0.875} & 0.762 & 0.781 & 0.764 & 0.672 & $+0.094$ $[+0.076,+0.113]$ \\
 & 4 & 1{,}461 & 0.26 & 0.38 & \best{0.894} & 0.846 & 0.836 & 0.847 & 0.799 & $+0.047$ $[+0.028,+0.068]$ \\
\midrule
C & 1 & 2{,}933 & 0.45 & 0.51 & \best{0.727} & 0.653 & 0.474 & 0.528 & 0.595 & $+0.074$ $[+0.040,+0.107]$ \\
 & 2 & 3{,}096 & 0.48 & 0.79 & \best{0.779} & 0.705 & 0.296 & 0.354 & 0.745 & $+0.034$ $[+0.007,+0.064]$ \\
 & 3 & 3{,}486 & 0.55 & 0.58 & 0.656 & 0.597 & 0.298 & 0.428 & \best{0.724} & $-0.069$ $[-0.100,-0.040]$ \\
 & 4 & 3{,}015 & 0.60 & 0.84 & \best{0.787} & 0.751 & 0.422 & 0.526 & 0.729 & $+0.036$ $[+0.013,+0.057]$ \\
\bottomrule
\end{tabular}
\caption{AUC for predicting UNI2-h feature drift (drift $>0.267$) from a single plane on two further microscopes, per scan. Floor: the scan's own drift noise floor (95th percentile). Lead: \bq{} minus the best other score. A fifth case of C with 43 matched tiles is omitted from the table (lead $+0.02$ $[-0.20,+0.25]$) but included in pooled figures.}
\label{tab:scanners}
\end{table*}

\begin{figure*}[t]
\centering
\includegraphics[width=0.85\linewidth]{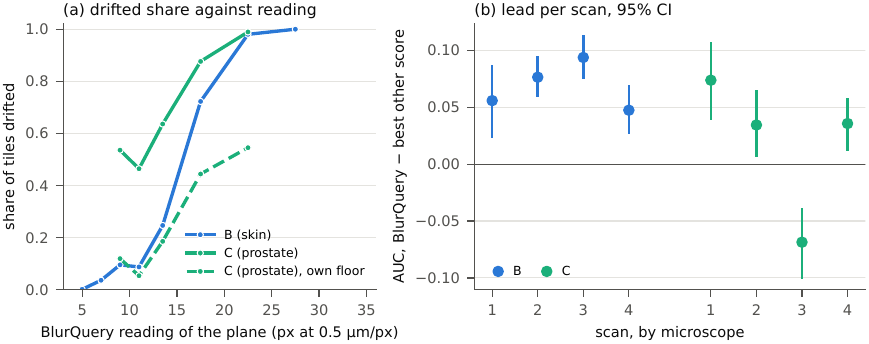}
\caption{Two further microscopes. (a) Share of tile z-levels whose UNI2-h features drift beyond 0.267, against the \bq{} reading (bins with at least 100 pairs); dashed: microscope C against its own noise floor. (b) AUC lead of \bq{} over the best other score on each scan, with field-bootstrap 95\% intervals.}
\label{fig:scanners}
\end{figure*}

\paragraph{Microscope B.} \bq{} leads on all four slides. Pooled, its AUC is 0.873 $[0.857, 0.889]$ against 0.805 for SML, a lead of $+0.069$ $[+0.053,+0.084]$; keeping the sharpest half of tile z-levels leaves 10\% drifted with \bq{} and 15--22\% with the other scores, from a base rate of 37\%. The largest thresholds meeting the 10\% and 20\% budgets are 13.1\px{} and 16.1\px{} (49\% and 74\% kept); the thresholds of microscope A, 10.2 and 12.0 native pixels, are 14.3 and 16.8\px{} at this sampling. The other scores are generally stronger here than on A, so the margin is smaller.

\paragraph{Microscope C.} Because the three planes are separate whole-specimen scans, features of matched tiles differ even when both are sharp: the noise floor is 0.54, twice that of microscopes A and B, and 68\% of pairs exceed the fixed threshold, so no threshold meets either budget. With the fixed threshold \bq{} leads on three of the four large cases and trails Tenengrad on one; pooled, 0.727 against 0.684 ($+0.043$ $[+0.022,+0.067]$). Against C's own floor the pooled lead is not distinguishable from zero (0.760 vs.\ 0.748; $+0.012$ $[-0.011,+0.036]$), and the budgets fall at 13.6\px{} and 17.5\px{}.

\paragraph{Choice of reference.} Choosing the reference plane by Tenengrad instead of by \bq{} leaves B unchanged in direction (pooled lead $+0.055$ $[+0.040,+0.070]$; all four slides above zero) and C slightly more favourable ($+0.066$ $[+0.041,+0.090]$).

\paragraph{Summary.} Of the eight scans with at least 200 tiles, \bq{} leads with an interval above zero on seven and trails on one. The drifted share starts to rise near the same reading on both microscopes (\cref{fig:scanners}a). Relative to microscope A at the same sampling, the budget thresholds differ by up to 1.2\px{}; C requires its own noise floor to meet either budget.

\section{DPDD: per-model results}
\begin{table*}[t]
\centering\small
\setlength{\tabcolsep}{2.6pt}
\resizebox{\linewidth}{!}{%
\begin{tabular}{@{}l ccc ccc ccc ccc ccc@{}}
\toprule
 & \multicolumn{3}{c}{Sharp + defocused} & \multicolumn{3}{c}{Within scene} & \multicolumn{3}{c}{Defocused only} & \multicolumn{3}{c}{Texture-stratified} & \multicolumn{3}{c}{Content confound} \\
\cmidrule(lr){2-4}\cmidrule(lr){5-7}\cmidrule(lr){8-10}\cmidrule(lr){11-13}\cmidrule(l){14-16}
Model & BQ & Cl. & $\Delta$ & BQ & Cl. & $\Delta$ & BQ & Cl. & $\Delta$ & BQ & Cl. & $\Delta$ & BQ & Cl. & $\Delta$ \\
\midrule
\multicolumn{16}{@{}l}{\emph{448\px{} tiles (3{,}000)}} \\
ConvNeXt-B & 0.899 & 0.800 & $+0.099$$^*$ & 0.874 & 0.825 & $+0.048$$^*$ & 0.858 & 0.782 & $+0.076$ & 0.851 & 0.797 & $+0.054$$^*$ & 0.559 & 0.657 & $-0.098$$^*$ \\
DINOv2 ViT-B/14 & 0.871 & 0.814 & $+0.058$$^*$ & 0.886 & 0.839 & $+0.048$$^*$ & 0.815 & 0.792 & $+0.024$ & 0.799 & 0.786 & $+0.014$ & 0.498 & 0.605 & $-0.107$$^*$ \\
CLIP ViT-B/16 & 0.861 & 0.792 & $+0.069$$^*$ & 0.832 & 0.794 & $+0.038$$^*$ & 0.820 & 0.772 & $+0.048$ & 0.809 & 0.780 & $+0.029$$^*$ & 0.313 & 0.415 & $-0.102$$^*$ \\
ViT-B/16 & 0.874 & 0.809 & $+0.066$$^*$ & 0.863 & 0.826 & $+0.037$$^*$ & 0.833 & 0.795 & $+0.038$ & 0.812 & 0.790 & $+0.022$ & 0.462 & 0.536 & $-0.074$$^*$ \\
ResNet-50 & 0.908 & 0.793 & $+0.115$$^*$ & 0.924 & 0.864 & $+0.060$$^*$ & 0.915 & 0.788 & $+0.127$ & 0.916 & 0.851 & $+0.065$$^*$ & 0.547 & 0.627 & $-0.080$$^*$ \\
\midrule
\multicolumn{16}{@{}l}{\emph{224\px{} tiles (14{,}000)}} \\
ConvNeXt-B & 0.860 & 0.804 & $+0.056$$^*$ & 0.865 & 0.853 & $+0.012$ & 0.777 & 0.816 & $-0.040$$^*$ & 0.766 & 0.826 & $-0.060$$^*$ & 0.488 & 0.604 & $-0.115$$^*$ \\
DINOv2 ViT-B/14 & 0.872 & 0.838 & $+0.034$$^*$ & 0.882 & 0.859 & $+0.023$$^*$ & 0.815 & 0.841 & $-0.025$$^*$ & 0.801 & 0.838 & $-0.036$$^*$ & 0.475 & 0.580 & $-0.105$$^*$ \\
CLIP ViT-B/16 & 0.789 & 0.731 & $+0.059$$^*$ & 0.711 & 0.674 & $+0.037$$^*$ & 0.649 & 0.645 & $+0.005$ & 0.694 & 0.745 & $-0.052$$^*$ & 0.284 & 0.413 & $-0.130$$^*$ \\
ViT-B/16 & 0.855 & 0.819 & $+0.037$$^*$ & 0.822 & 0.792 & $+0.030$$^*$ & 0.779 & 0.796 & $-0.017$ & 0.763 & 0.796 & $-0.033$$^*$ & 0.451 & 0.569 & $-0.118$$^*$ \\
ResNet-50 & 0.866 & 0.781 & $+0.085$$^*$ & 0.872 & 0.815 & $+0.057$$^*$ & 0.822 & 0.785 & $+0.037$ & 0.829 & 0.843 & $-0.014$ & 0.493 & 0.599 & $-0.106$$^*$ \\
\bottomrule
\end{tabular}
}
\caption{DPDD, AUC for predicting feature drift. For the 448-pixel defocused-only design, the significant lead holds for four of five models in aggregate; individual significance markers are not shown for that design. BQ: \bq{}; Cl.: best of Tenengrad, SML and variance of Laplacian, chosen post hoc per cell; $\Delta$: difference, $^*$scene-bootstrap 95\% interval excludes zero. Content confound: each score on the \emph{sharp} tile predicting that model's feature change under a pure 8\px{} shift; higher means the score is partly measuring content.}
\end{table*}

{\small
\section{A defocus estimator on tissue}
\label{sec:dmenet}
DMENet~\cite{lee2019dmenet} also outputs a blur amount in pixels, so it could in principle supply the transferable threshold of the main paper's Sec.~5. We ran its official code and released checkpoint on the 133-slide SlideInspect subset of Sec.~S6 (all 56 slides with blur and 77 clean ones; 5{,}966 tiles sampled with known probabilities, each cell weighted by the inverse of its tile's probability), at native resolution and upsampled 2$\times$ and 4$\times$, the latter being the sampling \bq{} uses. Its raw output is converted to a Gaussian $\sigma$ as in its evaluation code, tiles are read with the same margin and scored on the same 8-pixel cells and two-fold thresholds as every other method. Our inference wrapper reproduces the authors' released RTF maps to 0.017\px{}. A strictly increasing global rescaling preserves rankings and the set of attainable binary masks when thresholds are transformed accordingly; it cannot by itself improve rank-based AUC or the best attainable thresholded masks. Non-strict mappings can introduce ties, and the numerical threshold values depend on the units.

\begin{table}[h]
\centering\small
\setlength{\tabcolsep}{3pt}
\resizebox{\linewidth}{!}{%
\begin{tabular}{@{}lccccccc@{}}
\toprule
 & Threshold & \multicolumn{2}{c}{AUC} & & & & \\
Method & fold 0 / 1 & pooled & in-slide & F1 & Dice & FF\,\% & Slide \\
\midrule
DMENet, native & 0.86 / 0.70 & 0.907 & 0.815 & 0.385 & 0.388 & 6.23 & 0.797 \\
DMENet, 2$\times$ & 1.64 / 1.51 & 0.767 & 0.729 & 0.299 & 0.295 & 5.26 & 0.788 \\
DMENet, 4$\times$ & 2.78 / 2.71 & 0.841 & 0.733 & 0.312 & 0.234 & 3.32 & 0.756 \\
GrandQC & -- & 0.839 & 0.780 & 0.495 & 0.442 & 1.79 & 0.896 \\
FocusLiteNN & -- & 0.959 & 0.915 & 0.533 & 0.545 & 0.94 & 0.943 \\
Energy of Laplacian & -- & 0.963 & 0.926 & 0.561 & 0.474 & 0.35 & 0.940 \\
\bq{} (tiled) & 15.4 / 15.0 & \best{0.992} & \best{0.960} & \best{0.817} & \best{0.667} & \best{0.07} & \best{0.987} \\
\bottomrule
\end{tabular}}
\caption{DMENet on SlideInspect tissue (133-slide subset, 8-pixel cells, columns as in the main paper's Tab.~2; DMENet thresholds in Gaussian $\sigma$ pixels and BlurQuery thresholds in physical blur pixels, at each method's input scale). Against DMENet at its best scale, the displayed F1 difference is $+0.432$ (95\% slide-bootstrap CI $[+0.323,+0.537]$), Dice $+0.279$ $[+0.218,+0.340]$, in-slide AUC $+0.144$ $[+0.105,+0.186]$ and false flags $-6.1$ points $[-7.9,-4.6]$.}
\label{tab:dmenet}
\end{table}

DMENet is behind the three listed pathology/focus baselines in F1 and per-slide Dice at every scale, and upsampling does not improve either metric. Its threshold moves from 0.86 to 0.70 between folds at native resolution, and it flags about 3--6\% of the tissue on slides without blur, and its ranking of cells within a single slide, where no threshold is involved, is weaker than BlurQuery and the Laplacian at every tested scale. By stain, its pooled AUC at native resolution falls from 0.925 on H\&E to 0.752 on IHC (\bq{}: 0.995 and 0.966). This subset overlaps the test set and DMENet's best scale is chosen on it, which favours DMENet.

\paragraph{All 441 slides.} At that scale we then ran DMENet over every slide and scored it at pixel level with the main paper's Tab.~2 (same tiling and cells as above, its cell values repeated to pixels as for the other baselines; a PyTorch port of the official network that matches its sigma maps to 0.001\px{}): pooled AUC 0.925, in-slide AUC 0.818, F1 0.220, Dice 0.355, false flags 4.46\%, slide AUC 0.764, with thresholds of 1.02 and 0.80\px{} on the two folds. \bq{} minus DMENet is F1 $+0.563$ $[+0.496,+0.627]$, Dice $+0.289$ $[+0.222,+0.352]$, in-slide AUC $+0.136$ $[+0.100,+0.173]$ and false flags $-4.4$ points $[-4.8,-3.9]$. On FocusPath (Sec.~S1) its SRCC is 0.580. We did not adapt or fine-tune DMENet on tissue, so the result concerns the released estimator, not what its architecture could reach with tissue training.

}

\end{document}